%% file: arxiv.tex
\PassOptionsToPackage{table}{xcolor}
\documentclass[11pt,a4paper]{article}

\usepackage[numbers,sort&compress]{natbib}
\usepackage{polyu-vclab}

\input{preamble}

\usepackage{makecell}
\usepackage{braille}
\usepackage{wrapfig}

\providecommand{\eg}{e.g.}

\providecommand{\etc}{etc}

\setPolyULogo{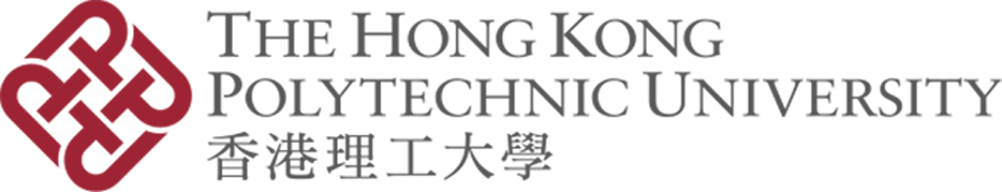}
\setVCLabLogo{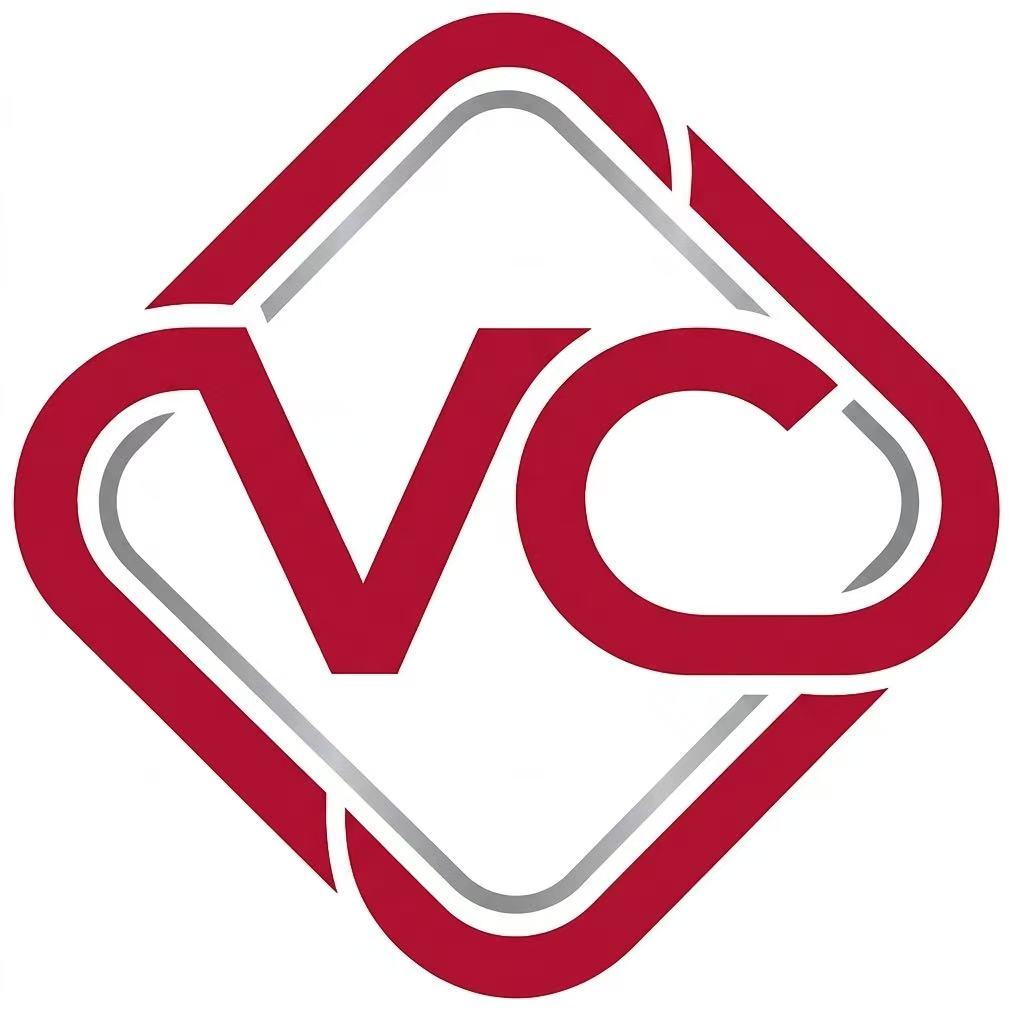}
\setEyebrow{PolyU VCLab\,\textbullet\,Preprint 2026}
\setReportTag{Visual Computing Lab\,\textperiodcentered\,The Hong Kong Polytechnic University}

\papertitle{Code-as-Agent: A Meta-Agent Automatically Evolving T2I Agents as Executable Programs}

\paperauthors{%
  Zhengqiang Zhang\affilmark{1,2}\quad
  Qiaosi Yi\affilmark{1,2}\quad
  Lingchen Sun\affilmark{1,2}\\[2pt]
  Xiangtao Kong\affilmark{1,2}\quad
  Rongyuan Wu\affilmark{1,2}\quad
  Lei Zhang\affilmark{1,2}\correspondmark
}

\paperaffil{%
  \affilmark{1}\,The Hong Kong Polytechnic University\quad
  \affilmark{2}\,OPPO Research Institute
}

\papernotes{%
  \correspondmark\,Corresponding author.%
}

\renewenvironment{abstract}{\begin{vclabAbstract}\noindent\textbf{Abstract.}\enspace}{\end{vclabAbstract}}

\makeatletter

\renewenvironment{figure*}[1][tbp]{\begin{vclaborigfigure}[#1]}{\end{vclaborigfigure}}
\newenvironment{figurefull}[1][t]{\begin{vclaborigfigure}[#1]}{\end{vclaborigfigure}}
\renewenvironment{table*}[1][tbp]{\begin{table}[#1]}{\end{table}}
\makeatother

\begin{document}
\maketitleVCLab

\input{sec/0_abstract}

\input{sec/1_intro}
\input{sec/2_related_work}
\input{sec/3_method}

\input{sec/4_experiment}
\input{sec/5_conclusion}
\input{sec/X_llm_statement}

\clearpage
\renewcommand{\twocolumn}[1][]{\par\noindent#1\par}
\input{sec/appendix_body}

\clearpage
{
  \small
  \bibliographystyle{ieeenat_fullname}
  \bibliography{main}
}

\end{document}

%% file: preamble.tex
\usepackage{xcolor}
\usepackage{listings}

\lstdefinestyle{agentcode}{
	language=Python,
	basicstyle=\small\ttfamily,
	keywordstyle=\bfseries,
	backgroundcolor=\color{black!3},
	frame=single,
	rulecolor=\color{black!15},
	framerule=0.4pt,
	framesep=0pt,
	xleftmargin=0pt,
	xrightmargin=0pt,
	aboveskip=0.6em,
	belowskip=0.6em,
	showstringspaces=false,
	keepspaces=true,
	columns=fullflexible
}

\lstdefinestyle{agentprompt}{
	basicstyle=\footnotesize\ttfamily,
	backgroundcolor=\color{black!2},
	frame=lines,
	rulecolor=\color{black!25},
	framerule=0.4pt,
	framesep=5pt,
	xleftmargin=0pt,
	xrightmargin=0pt,
	aboveskip=0.8em,
	belowskip=0.8em,
	showstringspaces=false,
	keepspaces=true,
	columns=fullflexible,
	breaklines=true,
	breakatwhitespace=false,
	breakautoindent=false,
	breakindent=0pt,
}

\usepackage[ruled,vlined,linesnumbered]{algorithm2e}

\usepackage{booktabs}
\usepackage{graphicx}
\usepackage[table]{xcolor}

\definecolor{firstcolor}{RGB}{170,45,45}
\definecolor{secondcolor}{RGB}{40,90,160}
\definecolor{thirdcolor}{RGB}{35,120,80}

\providecommand{\best}[1]{}
\providecommand{\second}[1]{}
\providecommand{\third}[1]{}

\renewcommand{\best}[1]{%
	\textcolor{firstcolor}{\textbf{#1}}}
\renewcommand{\second}[1]{%
	\textcolor{secondcolor}{\underline{#1}}}
\renewcommand{\third}[1]{%
	\textcolor{thirdcolor}{\textit{#1}}}

\usepackage{xr}

%% file: sec/0_abstract.tex
\begin{abstract}
Text-to-image (T2I) agents orchestrating multiple tools have recently attracted increasing attention. However, their reliance on hand-crafted tool chains hinders rapid iteration and limits the agent design space, leading to suboptimal performance. In this paper, we introduce \textbf{Code-as-Agent}, a meta-agent framework that represents a T2I agent as an executable program and automatically evolves it from a minimal seed into an increasingly capable agent program. Beginning with a program containing only a single image-generation call, the meta-agent repeatedly diagnoses its limitations, revises its code, and evaluates the revised program. This diagnosis--revision--evaluation loop replaces sporadic manual debugging with systematic automated evolution. By operating in program space rather than over fixed tool chains, the meta-agent can jointly evolve agent functionality and control flow, substantially broadening the space of possible agent designs. Once evolved, the resulting program directly serves as the T2I agent at deployment time. Experiments show that the evolved agents outperform manually designed workflows and achieve state-of-the-art performance across multiple T2I agent benchmarks. Moreover, they exhibit workflow structures and functional modules that are rather different from existing hand-crafted designs, providing evidence that program-space evolution can discover useful agent designs beyond existing manually designed workflows.
The code can be found at \href{https://github.com/PolyU-VCLab/CodeasAgent}{https://github.com/PolyU-VCLab/CodeasAgent}.
\end{abstract}

%% file: sec/1_intro.tex
\section{Introduction}

Text-to-image (T2I) generation aims to synthesize images that faithfully follow natural-language descriptions. Modern diffusion models~\cite{ldm,sdxl,sd3,flux} have achieved remarkable image quality and diversity, yet a single generation call provides limited capacity for reasoning about complex compositional constraints, grounding long-tail concepts, and correcting generation errors. To overcome these limitations, recent work has developed T2I agents~\cite{t2icopilot,layoutgpt,rpg,layoutllm,unifyagent,world2image,usketch,genclaw,genagent,genrouter} that combine large language model (LLM)~\cite{gpt3, cot, deepseekr1, scalinglaw} reasoning with image-generation models and auxiliary tools.

\begin{wrapfigure}{r}{0.46\textwidth}
\centering
\includegraphics[width=\linewidth]{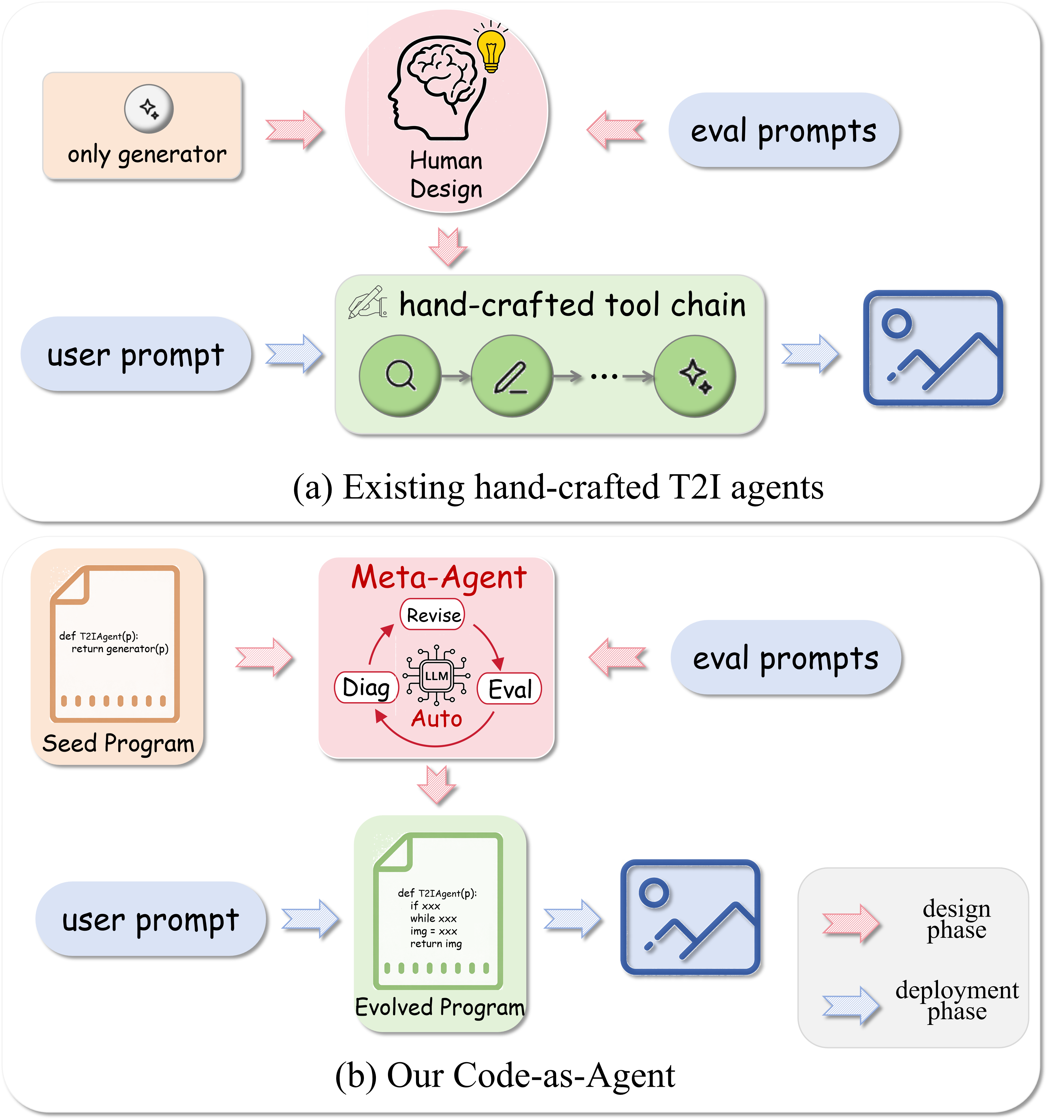}
\vspace{-6mm}
\caption{Comparison between existing T2I agents and our Code-as-Agent.
	(a) Existing agents rely on manually specified tools and their interconnections.
	(b) Code-as-Agent starts from a minimal image-generation program and uses a meta-agent to iteratively diagnose, revise, and evaluate it.
	The evolved program is fixed at deployment phase and directly serves as the prompt-to-image agent.}
\label{fig:framework}
\vspace{1mm}
\end{wrapfigure}

Existing T2I agents broadly explore several complementary workflow patterns. Prompt-enhancement methods~\cite{t2icopilot,promptexpanison,prism} use an LLM to rewrite user requests into descriptions better suited to a generation model. Feedback-based methods~\cite{t2icopilot,maestro} introduce a vision-language model (VLM)~\cite{llava,visualcot,spatialspeak,clip} to assess generated images and trigger regeneration or targeted correction. Retrieval-augmented methods~\cite{world2image,unifyagent} incorporate external knowledge or visual references to improve the generation of rare and previously unseen concepts. More recently, some agents~\cite{hint2gen,genclaw} have been developed to generate structured representations, such as SVG or HTML, as an intermediate visual canvas before rendering the final image. These directions have largely enriched the capabilities of T2I agents. However, as illustrated in Fig.~\ref{fig:framework}(a), most existing T2I agents rely heavily on experts to manually design tool components and their interconnections, resulting in hand-crafted tool chains that hinder rapid iteration and constrain the agent design space.

\newpage

In this work, we introduce \textbf{Code-as-Agent}, a meta-agent framework that replaces hand-crafted workflow with automated program evolution. As illustrated in Fig.~\ref{fig:framework}(b), we represent the entire T2I agent as an executable program with a fixed interface: it receives a text prompt and returns an image. The initial program is deliberately minimal, containing only a single call to an image generator. A meta-agent then repeatedly diagnoses, revises, and evaluates this program, gradually transforming the seed code into a more capable T2I agent. The resulting program can express not only sequences of tool calls, but also conditional branches, iterative refinement, dynamic tool dispatch, intermediate-state processing, \etc. This shifts agent design from manually constructing tool chains to jointly optimizing functionality and control flow in program space.

Code-as-Agent separates agent evolution from deployment. During evolution, it applies an iterative diagnosis--revision--evaluation loop to improve the agent program. It executes the current program on a validation set and analyzes the generated outputs to identify failure modes, then retrieves relevant information from an evolution memory that stores previous programs, evaluation results, diagnoses, and revisions. Candidate programs are checked for interface validity and execution correctness, evaluated on the validation set, and accepted only if they satisfy the validation criteria. After evolution, the resulting program is fixed and directly serves as the T2I agent, processing user prompts to produce images without test-time code revision. This separation ensures that performance gains stem from the reusable agent program rather than being introduced through prompt-specific test-time modifications.

Starting from a minimal seed program, Code-as-Agent automatically acquires capabilities such as conservative prompt rewriting and image editing for error correction. 
It also develops finer-grained control logic, such as adjusting classifier-free guidance (CFG)~\cite{cfg} strength based on the prompt, and implements new functionality, such as budget-aware editing strategy. These control strategies and functionalities are absent from the existing hand-crafted baselines~\cite{t2icopilot,promptexpanison,maestro,world2image,gensearcher,layoutgpt,genclaw}.
These capabilities and structures are not manually specified but instead emerged through iterative program evolution.
Using the same fixed image-generation backbone, we evaluate Code-as-Agent on five established T2I benchmarks, including GenAI-Bench~\cite{genai}, TIFA~\cite{tifa}, T2I-CompBench~\cite{t2icompbench}, GenEval++~\cite{geneval++}, and Qwen-Image-Bench~\cite{qib}.

The evolved agents achieve superior performance to the direct-generation seed and representative hand-crafted T2I agents~\cite{genclaw,gensearcher,t2icopilot,octot2i}, demonstrating the effectiveness of program evolution for automated T2I agent design.
Our contributions are threefold:
\begin{itemize}[leftmargin=1.1em]
	\item We introduce Code-as-Agent, a meta-agent framework that formulates a complete T2I agent as an executable program with a fixed prompt-to-image interface, enabling its functionality and control flow to be automatically evolved rather than manually specified.
	
	\item\looseness=-1 We develop a diagnosis-guided meta-agent that evolves a minimal seed program through a diagnosis--revision--evaluation loop, using an evolution memory and candidate validation to support reliable program updates.
	
	\item We demonstrate the consistent improvements of Code-as-Agent over direct generation and representative hand-crafted agents across five T2I benchmarks. We further analyze the functional modules and workflow structures discovered through program evolution.
\end{itemize}

%% file: sec/2_related_work.tex
\section{Related Work}

\textbf{Diffusion-Based Text-to-Image Generation}.
Diffusion models have substantially driven text-to-image (T2I) generation.
Latent diffusion models (LDMs)~\cite{ldm} improve efficiency by performing denoising in a compressed latent space, while DiT~\cite{dit} and SiT~\cite{sit} adopt transformer-based architectures over latent representations.
Recent methods~\cite{sdxl,sd3,frecas,gpstoken,ldmisae,zimage,qwen2} further improve visual quality, prompt alignment, and text rendering through advances in architectures, training strategies, and datasets.
Despite these advances, it remains challenging for a single generation call to reliably follow complex prompts.

\begin{figure*}[t]
	\centering
	\includegraphics[width=0.94\linewidth]{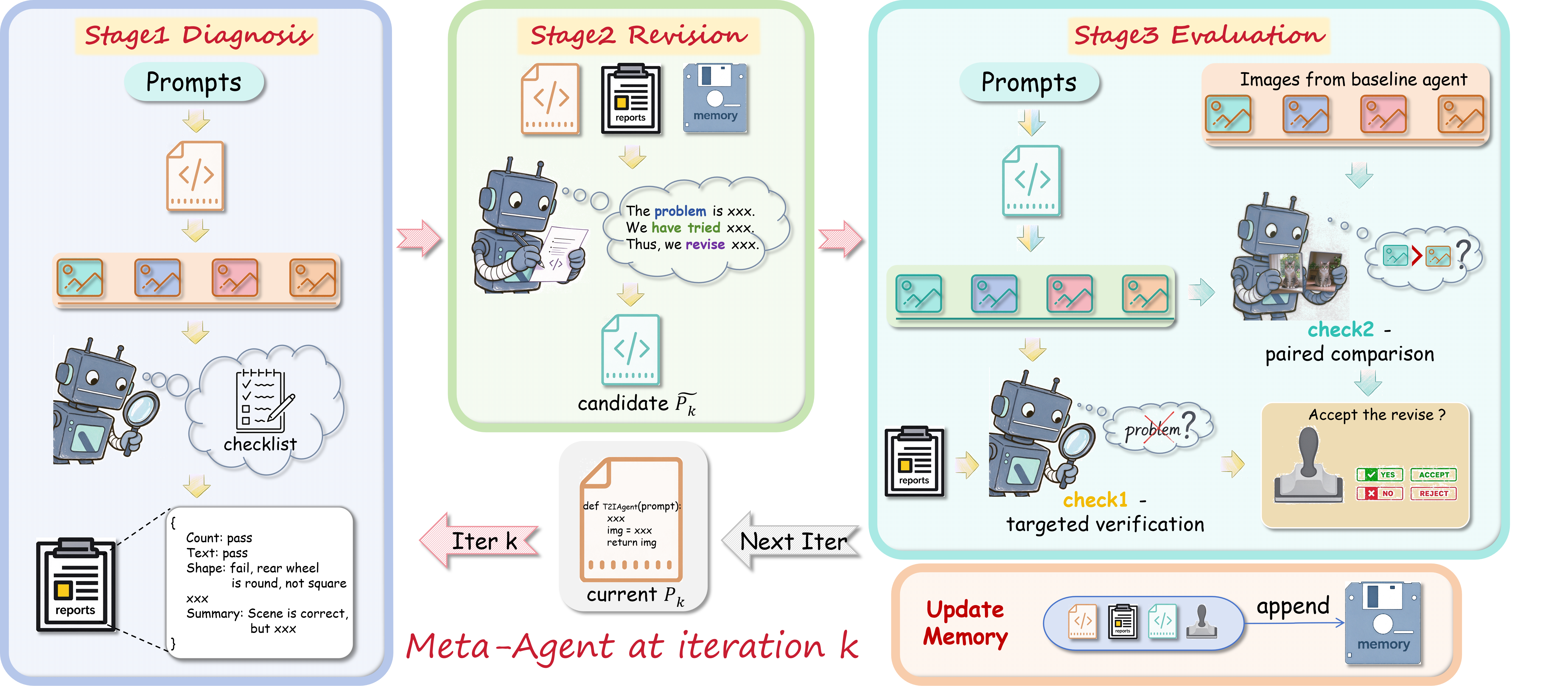}
	\vspace{-2mm}
	\caption{The meta-agent evolution loop in Code-as-Agent. Diagnosis identifies generation failures, revision produces a candidate program, and evaluation checks whether the candidate resolves the targeted problem and improves overall generation quality.}
	
	\label{fig:meta_agent}
	\vspace{-3mm}
\end{figure*}

\vspace{+1mm}
\noindent\textbf{Text-to-Image Agents}.
T2I agents~\cite{t2icopilot,promptexpanison,prism,world2image,unifyagent,genclaw,genevolve} address the above mentioned limitations by augmenting image generators with language-based reasoning and auxiliary tools.
Prompt-enhancement methods, including T2I-Copilot~\cite{t2icopilot}, prompt expansion~\cite{promptexpanison}, and PRISM~\cite{prism}, translate user requests into model-friendly descriptions.
Feedback-based methods~\cite{t2icopilot,maestro} assess generated images and use visual feedback to guide regeneration or editing.
Retrieval-augmented systems, such as World-to-Image~\cite{world2image}, Gen-Searcher~\cite{gensearcher}, and Unify-Agent~\cite{unifyagent}, incorporate external knowledge or visual references to better ground unfamiliar concepts.
Other approaches introduce explicit intermediate representations: LayoutGPT~\cite{layoutgpt}, RPG~\cite{rpg}, and LayoutLLM~\cite{layoutllm} use spatial layouts or regional decompositions, while U-Sketch~\cite{usketch} and GenClaw~\cite{genclaw} explore sketches or structured visual canvases before rendering.
Several recent T2I systems incorporate memory or skills into predefined workflows.
OctoT2I~\cite{octot2i} uses automatically accumulated knowledge to guide selection among models with different capabilities.
GenEvolve~\cite{genevolve} distills visual experience into reusable prompts and references, while GEMS~\cite{gems} equips agents with persistent memory and executable skills.

Despite their impressive capabilities, most existing T2I agents rely on a human-designed scaffold.
The available tools, interfaces, and high-level control flow are specified in advance, even when the agent can dynamically select actions within this scaffold.
Extending the scaffold typically requires manual redesign of the complete agent program, constraining the design space and increasing human effort.

\vspace{+1mm}
\noindent\textbf{Automatic Optimization of LLM-based Agents}.
Automatic agent optimization has been explored in LLM-based systems.
OPRO~\cite{opro} and PromptBreeder~\cite{promptbreeder} focus on instruction optimization, while EvoAgent~\cite{evoagent} and GEPA~\cite{gepa} use evolutionary approaches to improve agent configurations.
Self-Taught Optimizer~\cite{stop} and AlphaEvolve~\cite{alphaevolve} extend LLM-driven optimization to executable programs.
These methods demonstrate that LLMs can optimize instructions, agent configurations, and executable programs.
However, they do not address the evolution of complete T2I agents, which requires evaluating visual outputs and translating generation failures into program revisions.

Our Code-as-Agent fills this gap via an image-specific diagnosis--revision--evaluation loop, which evolves an executable program to map a text prompt to an image.

%% file: sec/3_method.tex
\section{Method}
\label{sec:method}

Code-as-Agent automatically designs text-to-image (T2I) agents by evolving executable programs.
Starting from a minimal seed program, a meta-agent diagnoses generation failures, proposes local code edits, and evaluates the resulting candidates on a validation set.
A candidate is retained only if it resolves the targeted problem and improves overall generation quality.
We first present the overall framework (Sec.~\ref{sec_framework}), then describe in detail the program representation (Sec.~\ref{sec_code}) and the evolution loop (Sec.~\ref{sec_loop}).

\subsection{Overall Framework}
\label{sec_framework}

Existing T2I agents~\cite{t2icopilot,genclaw,prism,gensearcher,world2image,layoutgpt,unifyagent} often rely on hand-crafted tool chains: experts manually select the components and specify how they are connected. This design process limits rapid iteration and constrains the space of possible agents.
In contrast, Code-as-Agent represents an agent as an executable program with a fixed prompt-to-image interface. Evolution starts from a minimal seed containing a single image-generation call. A meta-agent then repeatedly diagnoses, revises, and evaluates the program, shifting agent design from manually constructing tool chains to jointly optimizing functionality and control flow in program space.
As shown in Fig.~\ref{fig:meta_agent}, each iteration consists of diagnosis, revision, and evaluation.
At iteration $k$, diagnosis evaluates images generated by the current program $P_k$ against a predefined checklist and produces a report.
Revision uses this report, together with records retrieved from evolution memory, to produce a candidate program $\widetilde{P}_k$.
Evaluation then checks whether the candidate resolves the targeted problem, and improves overall generation quality relative to $P_k$.
The candidate replaces $P_k$ only if it passes both checks.

We formulate the agent design as an optimization problem over valid programs:
\begin{equation}
	P_{\mathrm{opt}}
	=
	\operatorname*{arg\,max}_{P \in \mathcal{P}_{\mathrm{valid}}}
	J(P; \mathcal{D}_{\mathrm{val}}),
\end{equation}
where $\mathcal{P}_{\mathrm{valid}}$ contains programs that satisfy the interface and execution constraints, $\mathcal{D}_{\mathrm{val}}$ is the validation set, and $J$ measures generation quality with respect to prompt requirements.
This objective describes the design goal. The evolution procedure approximates it through diagnosis-guided edits and comparison-based selection.

Because $J$ is non-differentiable and $\mathcal{P}_{\mathrm{valid}}$ is open-ended, Code-as-Agent searches this space through iterative edits and evaluation, returning an approximate solution $P^\star$:
\begin{equation}
	P_1 \rightarrow
	\overbrace{
		\mathrm{Diag} \rightarrow
		\mathrm{Revise} \rightarrow
		\mathrm{Eval}
	}^{\text{Iteration }1}
	\rightarrow P_2
	\rightarrow \cdots \rightarrow P^\star,
\end{equation}
where $P_1$ is the seed program and each transition follows the three-stage cycle.
Evolution is performed offline on a validation set that is disjoint from the test set.
The resulting program $P^\star$ is fixed at inference time and deployed without further program revision.
We refer to these two phases as the \emph{design phase}, in which the agent structure is optimized, and the \emph{deployment phase}, in which the fixed program is executed for each user prompt.

\subsection{Code Representation}
\label{sec_code}

{\looseness=-1
\textbf{Executable Representation.}
An effective representation for automated agent design should support arbitrary control flow and autonomous revision.
Yet most T2I agents are assembled manually: designers select the tools, prescribe their execution order, and specify the branching and retry logic that connects them.
These workflows offer limited fine-grained control, cannot readily support new functionality beyond their predefined tools, and require human effort to revise.
As a result, the design space of an agent is bounded by what its designers anticipated.\par}

To overcome this issue, we represent each agent as a single executable Python program.
The program explicitly encodes control flow and intermediate state while allowing the meta-agent to implement new functions and tools rather than merely composing a fixed tool set.
It thus provides a unified representation for updating both functionality and execution structure.
Moreover, code is extensively represented in LLM training, making it a natural medium for LLM-based revision.
The meta-agent can thus modify the agent directly through local, traceable code edits.

\vspace{+1mm}
\noindent\textbf{Interface and Constraints.}
All programs share a common interface that takes a prompt and returns an image:
\begin{lstlisting}[style=agentcode]
 def T2IAgent(prompt: str) -> Image:
    ...
    return img
\end{lstlisting}
A program may use Python libraries, such as scikit-image and PIL, for further image processing, as well as two predefined primitives: \texttt{call\_visual\_llm}, which invokes an LLM with visual-understanding capabilities, and \texttt{generate\_image}, which invokes an image generator with editing capabilities.
These primitives provide access to model capabilities.
The meta-agent can implement additional functions and tool-like operations in Python, as well as determine how to compose them, maintain intermediate state, and control execution.
The interface and execution constraints remain fixed throughout evolution.
An accepted candidate must satisfy these constraints and return an image for every validation prompt.

\vspace{+1mm}
\noindent\textbf{Initialization and Edits.}
The evolution starts from a minimal seed program:
\begin{lstlisting}[style=agentcode]
 def T2IAgent(prompt: str) -> Image:
    img = generate_image(prompt)
    return img
\end{lstlisting}
The seed contains a single generation call and no additional modules or control logic, limiting the structural priors introduced by manual design.
The meta-agent modifies the program through three line-number-based operations: \texttt{insertion}, \texttt{deletion}, and \texttt{replacement}.
Each operation specifies the affected line or range and, where applicable, the new code.
Because each edit is local and explicit, changes to functionality and control flow remain traceable and reversible, allowing accepted improvements to accumulate over successive iterations.

\subsection{The Evolution Loop}
\label{sec_loop}

The executable representation provides a flexible design space, but effective revision requires feedback on shortcomings of the current program.
Code-as-Agent uses visual evidence to guide program changes and evaluates each candidate before accepting it.
As illustrated in Fig.~\ref{fig:meta_agent}, each iteration has three stages.
\textit{Diagnosis} identifies prompt requirements that the current program fails to satisfy.
\textit{Revision} addresses a selected problem with a local code edit.
\textit{Evaluation} determines whether the edit resolves that problem and improves performance across the validation set.

\vspace{+1mm}
\noindent\textbf{Diagnosis.}
\label{sec:diagnosis}
Diagnosis provides feedback to guide revisions.
To make this feedback actionable, it should identify concrete mismatches between prompts and generated images, link each mismatch to the relevant prompt and requirement, and use consistent criteria across revisions.
We use a predefined checklist for diagnosis.
For each prompt in the validation set $\mathcal{D}_{\mathrm{val}}$, the current program generates an image, which a vision-language model (VLM)~\cite{visualbert, lxmert, flamingo} evaluates against each applicable checklist rule.
If the precondition of a rule is absent from the prompt, the rule is marked as inapplicable rather than failed.
The resulting report links each failure to its prompt, generated image, and rule, making the identified defects actionable.
The rules are fixed throughout evolution so that failures can be compared consistently across iterations.
The individual audits are aggregated into a report that summarizes the types and frequency of failures.
The checklist focuses on factual requirements that can be assessed from an image and commonly occur in T2I prompts (see Tab.~\ref{tab:rules} in \textbf{Appendix~\ref{appendix:checklist}}).
Fig.~\ref{fig:meta_agent} illustrates an example: the count and text rules pass, while the attribute rule fails because the prompt specifies a square rear wheel but the generated image shows a round one.

\vspace{+1mm}
\noindent\textbf{Revision.} Revision converts a diagnosis into a candidate program through problem formulation, memory retrieval, and local editing.
The meta-agent addresses one problem at a time.
It summarizes one primary problem in the diagnosis report and identifies the violated requirement as the revision target.
If an attempt is rejected, the meta-agent continues to address the same target.
If the number of consecutive rejected attempts reaches $A_{\max}$, the current program is diagnosed again, and a new target is selected from the refreshed report.
Once a candidate is accepted, the updated program is diagnosed again to determine the next target.

To avoid repeating failed edits, the meta-agent retrieves relevant records from evolution memory.
It generates keywords describing the problem, intended change, and rationale, then retrieves the top-$k$ matching records.
Each record contains the problem, the proposed revision, the decision, and the associated rationale or evaluation feedback.
These records provide positive precedents, which indicate edits that worked on similar defects, and negative precedents, which help avoid edits that have already failed.
At the end of each iteration, the diagnosis report, the current and candidate programs, and the decision with its rationale are appended to evolution memory (Fig.~\ref{fig:meta_agent}).

Given the current program, the selected problem, and the retrieved records, the meta-agent proposes a local edit.
Applying the edit yields the candidate $\widetilde{P}_k$, which undergoes a syntax check for interface and grammar before evaluation.

\vspace{+1mm}
\noindent\textbf{Evaluation}.
Evaluation serves two complementary purposes: verifying that a candidate resolves the diagnosed issue and assessing how well its images match the prompts relative to those generated by the current program.
Checklist-based diagnosis provides a useful signal for locating defects, but its judgments may be imperfect and are therefore insufficient on their own to confirm that the visual quality is improved.
We accordingly use targeted verification and paired comparison, as shown in Fig.~\ref{fig:meta_agent}.

\vspace{+1mm}
\noindent\textbf{Check 1: Targeted Verification.}
We first evaluate $\widetilde{P}$ on the validation set. An VLM verifier receives the diagnostic evidence and the generated images of the candidate program, then determines whether the identified issue has been resolved. It returns a binary decision with a brief justification.

\vspace{+1mm}
\noindent\textbf{Check 2: $2\times2$ Paired Comparison.}
To compare how well the two programs satisfy prompt requirements, we generate images from both programs using the same prompts.
For each prompt, we arrange the candidate and baseline images in a two-row grid, reversing their left--right positions across rows.
The judge evaluates each row independently, considers the differences between the two images, and selects the image that better matches the prompt.
If the candidate image is preferred in both rows, the prompt is a win. If the baseline image is preferred in both rows, it is a loss. If the preferences differ, it is a tie.
Reversing the image positions helps reduce positional bias, while requiring agreement between the two evaluations increases confidence in the comparison outcome.
We aggregate the outcomes into wins $w$, losses $\ell$, and ties. Check 2 passes if
\begin{equation}
	w > \ell + \delta,
\end{equation}
where the default margin is $\delta = 5$. A candidate is accepted only if it passes both Check 1 and Check 2.

Algo.~\ref{alg:evolve} in \textbf{Appendix~\ref{appendix:algorithm}} summarizes the whole process.

%% file: sec/4_experiment.tex
\section{Experiments}
\label{sec:exp}

We evaluate our Code-as-Agent on T2I generation.
Sec.~\ref{sec:exp_setup} describes the experimental setup and benchmarks.
Sec.~\ref{sec:exp_main} compares Code-as-Agent with existing text-to-image methods.
Sec.~\ref{sec:exp_evolution} analyzes the evolution process and resulting programs,
and Sec.~\ref{sec:exp_braille} examines its generalized applicability to braille image synthesis.

\subsection{Experimental Setup}
\label{sec:exp_setup}

\textbf{Experiment Setting.}
To evaluate the effectiveness of our proposed Code-as-Agent, we conduct experiments by applying it with two image generation backbones:
(1) \texttt{Qwen-Image-2.1}~\cite{qwen2}, an open-source model that unifies T2I generation and image editing with 7B parameters;
and (2) \texttt{Gemini-3.1-Flash-Image}~\cite{gemini3.1flashimage}, a closed-source model developed by Google DeepMind for T2I generation and image editing, accessed through the API.
We employ GPT-5.6-Sol~\cite{gpt56} as both the LLM and VLM backend in the programmed agent and the meta-agent framework (including diagnosis, revision and evaluation).
More detailed settings (including validation set $\mathcal{D}_{\mathrm{val}}$ and instruction prompts in the evolution loop) can be found in \textbf{Appendix~\ref{appendix:prompts}}.

\vspace{+1mm}
\noindent\textbf{Benchmarks.}
We evaluate Code-as-Agent on five benchmarks spanning complementary aspects of T2I generation.
For semantic faithfulness, GenAI-Bench~\cite{genai} comprises 1,600 prompts covering basic visual compositions and advanced reasoning, while TIFA~\cite{tifa} provides a complementary, fine-grained assessment of text-image correspondence through visual question answering.
For compositional instruction following, we adopt T2I-CompBench~\cite{t2icompbench} and GenEval++~\cite{geneval++}, comprising 2,400 prompts across eight categories and 280 prompts across seven categories, respectively.
Beyond semantic and compositional alignment, the recent Qwen-Image-Bench~\cite{qib} assesses visual quality, creative capabilities, and text rendering, using 1,000 prompts per language in Chinese and English.

\subsection{Comparison with Existing Methods}
\label{sec:exp_main}
\input{tables/tab_comparsion}

\input{figures/fig3}

\textbf{Compared Methods.}
We compare our method against three groups of methods. \emph{Direct Generation} makes a single call to the image generation backbone without agent-based refinement. It also serves as the seed program of our Code-as-Agent.
\emph{T2I Agents} include GEMS~\cite{gems}, VisualPrompter~\cite{visualprompter}, T2I-Copilot~\cite{t2icopilot}, Gen-Searcher~\cite{gensearcher}, OctoT2I~\cite{octot2i}, Qwen-PE~\cite{qwen2} and GenClaw~\cite{genclaw}. These methods use hand-crafted agent workflows for T2I generation.
\emph{Evolutionary Prompt Optimization} is represented by GEPA~\cite{gepa}, a general-purpose evolutionary agent framework that we apply to refine T2I prompts.

\vspace{+1mm}
\noindent\textbf{Overall Performance.}
Tab.~\ref{tab:benchmark_results_v1} shows that Ours (Gemini) achieves the best average rank of 2.00, outperforming all three groups of methods: direct generation (3.60 for Gemini), hand-crafted T2I agents (3.00 for GenClaw, the strongest agent method), and evolutionary prompt optimization (7.00 for GEPA).
Our method ranks first on TIFA and Qwen-Image-Bench, second on GenEval++, and third on both GenAI-Bench and T2I-CompBench. It is the only method to rank among the top 3 on all five benchmarks, demonstrating consistently strong performance across the evaluated tasks rather than gains concentrated on a single benchmark.
In contrast, GenClaw ranks first on GenAI-Bench and GenEval++ but fourth on TIFA and fifth on T2I-CompBench, while GEPA achieves the best T2I-CompBench score but ranks eighth or lower on the remaining benchmarks.
This broad competitiveness is consistent with the benefits of combining fine-grained programmatic control with automated search over program spaces.

\vspace{+1mm}
\noindent\textbf{Improvements over Direct Generation.}
Matched-backbone comparisons isolate the gains over the direct-generation seed.
Our Qwen-based variant improves on direct Qwen generation across all five benchmarks, reducing the average rank from 11.20 to 4.80.
Specifically, it increases GenAI-Bench from 0.7617 to 0.8580, TIFA from 0.8373 to 0.8803, and T2I-CompBench from 0.4452 to 0.5525.
The largest gain is observed on GenEval++, where performance rises from 34.64 to 75.71,
an improvement of 41.07. Qwen-Image-Bench also improves from 53.03 to 54.81. These results show that evolving the agent program can substantially improve performance without changing the underlying generator.

The gains with Gemini are smaller and more selective because Gemini is already a substantially strong baseline. Nevertheless, our method improves its average rank from 3.60 to 2.00 and increases scores on four of the five benchmarks. The strength of the Gemini baseline also makes agent-based improvement nontrivial: GenClaw scores below direct Gemini on both TIFA (0.8779 vs.\ 0.8850) and Qwen-Image-Bench (57.47 vs.\ 59.91), whereas our method improves both to 0.8863 and 60.03, respectively.

\vspace{+1mm}
\noindent\textbf{Qualitative Results.}
Fig.~\ref{fig:compare} illustrates improved constraint adherence over direct generation. Ours (Qwen) correctly renders the key count and yellow tires, while Direct (Qwen) adds an extra key and colors the car body yellow. Ours (Gemini) avoids the extra toothbrush and chair generated by Direct (Gemini), even with long prompts. 
Our method better preserves both explicit constraints and scene details.

We present the detailed scores of each benchmark and more visual results in \textbf{Appendices~\ref{appendix:benchmarks} and~\ref{appendix:visualresult}}, respectively.

\begin{figurefull}[t]
	\centering
	\begin{minipage}[t]{0.49\linewidth}
		\centering
		\includegraphics[width=\linewidth]{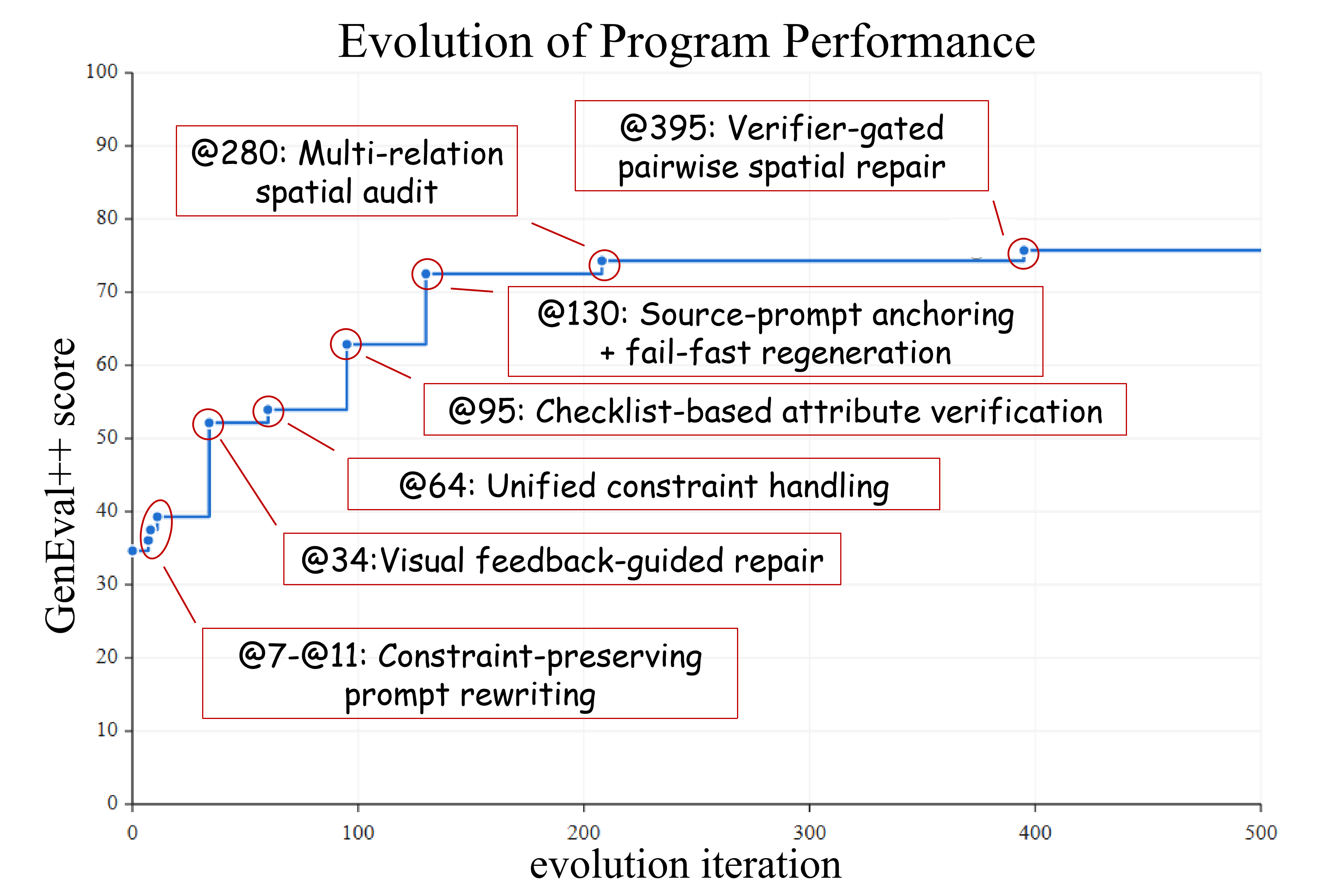}
		\vspace{-3mm}
		\caption{Evolution process of Code-as-Agent (Qwen).}
		\label{fig:envolve}
	\end{minipage}\hfill
	\begin{minipage}[t]{0.49\linewidth}
		\centering
		\includegraphics[width=\linewidth]{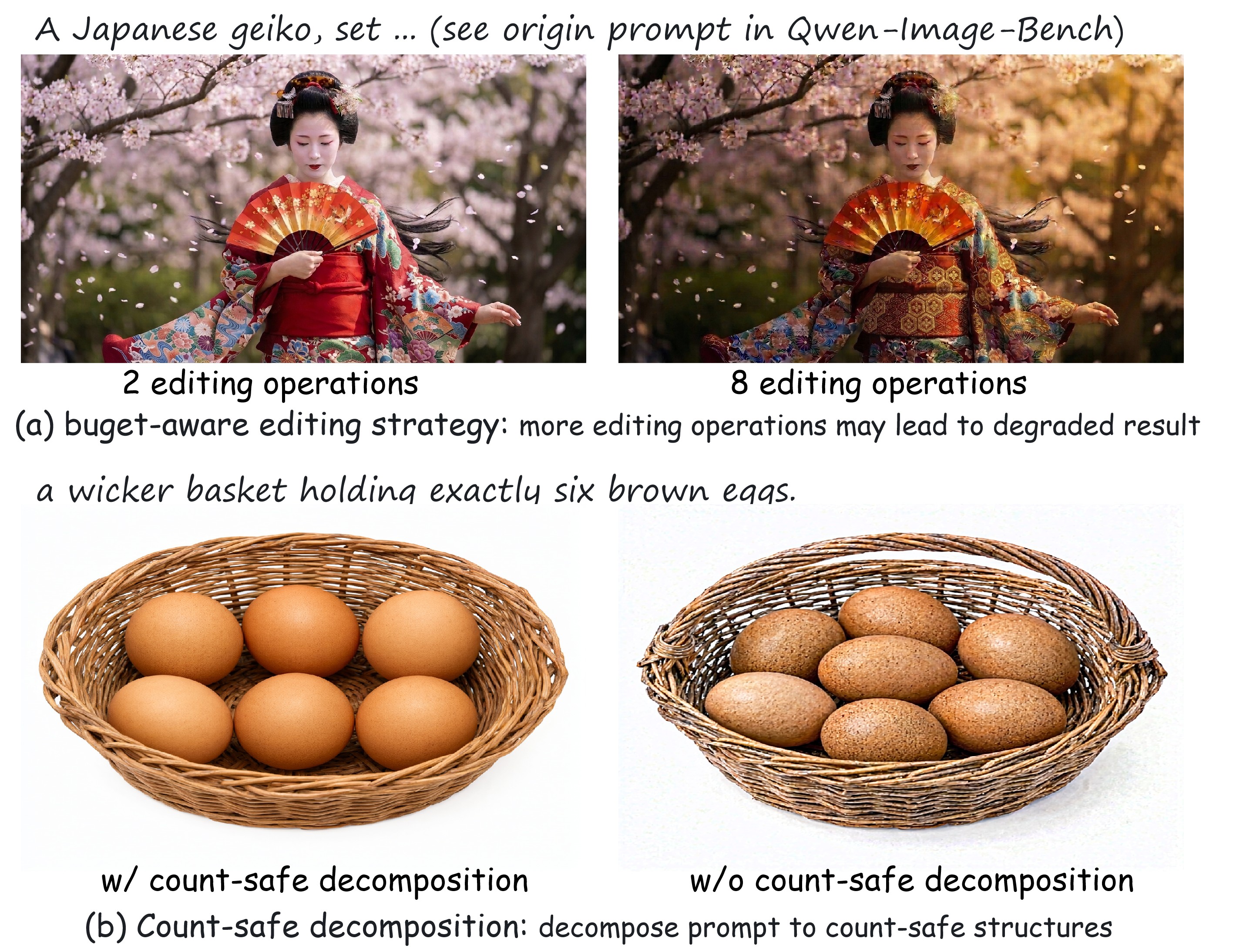}
		\vspace{-3mm}
		\caption{Examples of new functionalities.}
		\label{fig:newfunc}
	\end{minipage}
\end{figurefull}

\subsection{Evolution Analysis}
\label{sec:exp_evolution}

\textbf{Rapid Early Progress and Diminishing Gains.}
We analyze the evolution of Code-as-Agent with Qwen-Image-2.1~\cite{qwen2}
on GenEval++~\cite{geneval++}. Fig.~\ref{fig:envolve} plots best-so-far
performance over 500 evolution iterations and highlights representative
program changes. Seven of the nine record improvements occur within
the first 200 iterations, increasing the score from 34.64 to 72.50
and accounting for 92.2\% of the total gain. The remaining 300 iterations
add 3.21 points, reaching a final score of 75.71, with each of the
last two improvements contributing less than two points. The intervals
between record improvements also increase, indicating diminishing
returns as the search progresses. A qualitatively similar trajectory
is reported for GEPA~\cite{gepa}, with substantial early gains followed
by smaller, intermittent improvements.
On the other hand, the evolution shifts from refining established T2I workflows, such as constraint-preserving prompt rewriting and feedback-guided editing, toward more targeted, diagnosis-driven interventions, exemplified by spatial repair, as shown in Fig.~\ref{fig:envolve}.

\vspace{+1mm}
\noindent\textbf{New Functionality.}
During evolution, Code-as-Agent discovers a range of functionalities beyond those commonly found in the hand-designed agents, including revisions that are not ultimately retained. For example, the Gemini-based agent prioritizes candidate edits and limits the image editor to at most two calls per image. Its program comments motivate this constraint by the diminishing returns of repeated edits, which may sometimes degrade image quality. The example in Fig.~\ref{fig:newfunc} is consistent with this rationale: the result after two edits appears more natural than that after eight.

The Qwen-based agent develops a structured prompt for object counting. It places the target count at the beginning of the prompt, assigns each instance a distinct visible position, and adds constraints to reduce ambiguity. As shown in Fig.~\ref{fig:newfunc}, this decomposition improves count accuracy in the illustrated example.
These examples show that program evolution can explore new functionalities beyond existing hand-designed workflows.
At the same time, the discovered strategies still largely remain within the existing paradigm: they primarily change how \texttt{call\_visual\_llm} and \texttt{generate\_image} are invoked and coordinated, rather than introducing new paradigm.

\vspace{+1mm}
\noindent\textbf{Expressive and Fine-grained Control Flow.}
The evolved programs enable more expressive and fine-grained control over generation than a fixed sequence of tool calls.
For example, the evolved Code-as-Agent (Qwen) program contains about
180 conditional branches, 40 for-loops, and 4 while-loops, with a maximum nesting depth of 7. It also increases the CFG strength for prompts that specify object counts or contain text, which are rarely considered by existing T2I agents.
This branching and iterative structure supports decisions at multiple stages and levels of execution, rather than limiting control to a coarse-grained generate--verify--edit loop.

\input{tables/braille}

\subsection{Braille Image Synthesis}
\label{sec:exp_braille}

We further evaluate whether Code-as-Agent can be generalized to a specialized image-generation task: synthesizing braille in natural scenes. This task is challenging for both the Qwen and Gemini generators. To guide evolution, we use three checks during candidate evaluation: \texttt{is\_braille} verifies the presence of braille rather than ordinary text; \texttt{is\_natural} assesses whether the braille is integrated into the scene; and \texttt{read\_braille} uses BrailleQwen~\cite{brailleqwen} to check the rendered characters.

{\looseness=-1
We evaluate on 259 prompts derived from the natural braille images in~\cite{brailleqwen}. We report two metrics: \textsc{Fail}, the number of images that render ordinary text instead of braille, and character error rate (CER), which measures transcription errors in the rendered braille. Lower values are better for both metrics.
The results are shown in Tab.~\ref{tab:braille}. We see that direct generation with Qwen renders ordinary text instead of braille in 182 of the 259 cases, while direct generation with Gemini yields a CER of 0.9375. In contrast, Code-as-Agent (Braille) renders braille in nearly all cases and achieves a CER of 0.1781. These results suggest that task-specific evaluation signals can help Code-as-Agent adapt to specialized visual domains without manually designing a new agent workflow. \par}

Beyond benchmark performance, braille image synthesis is a meaningful example of accessibility-oriented content creation: reliable rendering of braille in natural scenes could support the design and prototyping of inclusive visual materials. While image-based braille does not replace tactile braille, this experiment points to a broader opportunity to make specialized generation tasks more accessible to creators with limited domain-specific tooling.

%% file: tables/tab_comparsion.tex
\begin{table*}[t]
	\centering
	\caption{
		Comparison on five text-to-image benchmarks.
		The top three results are marked in
		\best{bold red}, \second{underlined blue}, and
		\third{italic green}, respectively.
		Lower ranks and higher scores are better.
	}
	\vspace{-3mm}
	\label{tab:benchmark_results_v1}
	
	\footnotesize
	\setlength{\tabcolsep}{3.5pt}
	\renewcommand{\arraystretch}{1.12}
	
	\resizebox{\textwidth}{!}{%
		\begin{tabular}{@{}ll *{11}{r}@{}}
			\toprule
			Method & Gen.
			& \multicolumn{2}{c}{GenAI-Bench}
			& \multicolumn{2}{c}{TIFA}
			& \multicolumn{2}{c}{T2I-CompBench}
			& \multicolumn{2}{c}{GenEval++}
			& \multicolumn{2}{c}{Qwen-Image-Bench}
			& Avg. Rank $\downarrow$ \\
			
			\cmidrule(lr){3-4}
			\cmidrule(lr){5-6}
			\cmidrule(lr){7-8}
			\cmidrule(lr){9-10}
			\cmidrule(lr){11-12}
			
			& &
			Rank $\downarrow$ & Score $\uparrow$ &
			Rank $\downarrow$ & Score $\uparrow$ &
			Rank $\downarrow$ & Score $\uparrow$ &
			Rank $\downarrow$ & Score $\uparrow$ &
			Rank $\downarrow$ & Score $\uparrow$ & \\
			
			\midrule
			
			\rowcolor{gray!12} \multicolumn{13}{@{}l}{\textit{(a) Direct Generation}} \\
			\addlinespace[2pt]
			
			Direct (Qwen) & Q
			& 12 & 0.7617
			& 12 & 0.8373
			& 12 & 0.4452
			& 12 & 34.64
			& 8 & 53.03
			& 11.20 \\
			
			Direct (Gemini) & G
			& \second{2} & \second{0.8696}
			& \second{2} & \second{0.8850}
			& 8 & 0.5443
			& 4 & 78.57
			& \second{2} & \second{59.91}
			& \third{3.60} \\
			
			\addlinespace[5pt]
			\rowcolor{gray!12} \multicolumn{13}{@{}l}{\textit{(b) T2I Agents}} \\
			\addlinespace[2pt]
			
			VisualPrompter & F
			& 11 & 0.7750
			& 10 & 0.8614
			& 10 & 0.5205
			& 11 & 42.86
			& 12 & 30.35
			& 10.80 \\
			
			T2I-Copilot & F
			& 7 & 0.8128
			& 9 & 0.8681
			& 9 & 0.5238
			& 9 & 65.36
			& 9 & 45.19
			& 8.60 \\
			
			Gen-Searcher & Q
			& 10 & 0.7871
			& 11 & 0.8567
			& 11 & 0.4463
			& 7 & 67.50
			& 5 & 56.09
			& 8.80 \\
			
			OctoT2I & S
			& 9 & 0.7929
			& 5 & 0.8768
			& \second{2} & \second{0.5725}
			& 10 & 52.14
			& 11 & 42.65
			& 7.40 \\
			
			GEMS & Z
			& 6 & 0.8243
			& 7 & 0.8720
			& 4 & 0.5571
			& \third{3} & \third{86.50}
			& 7 & 53.13
			& 5.40 \\
			
Qwen-PE & Q
& 5 & 0.8551
& 6 & 0.8759
& 7 & 0.5519
& 6 & 72.50
& \third{3} & \third{57.84}
& 5.40 \\

			GenClaw & G
			& \best{1} & \best{0.8746}
			& 4 & 0.8779
			& 5 & 0.5549
			& \best{1} & \best{92.86}
			& 4 & 57.47
			& \second{3.00} \\
			
			\addlinespace[5pt]
			\rowcolor{gray!12} \multicolumn{13}{@{}l}{%
				\textit{(c) Evolutionary Prompt Optimization}} \\
			\addlinespace[2pt]
			
			GEPA\textsuperscript{*} & Q
			& 8 & 0.8103
			& 8 & 0.8690
			& \best{1} & \best{0.5849}
			& 8 & 66.43
			& 10 & 43.14
			& 7.00 \\
			
			\midrule
			\rowcolor{gray!12} \multicolumn{13}{@{}l}{\textit{(d) Ours}} \\
			\addlinespace[2pt]
			
			Ours (Qwen) & Q
			& 4 & 0.8580
			& \third{3} & \third{0.8803}
			& 6 & 0.5525
			& 5 & 75.71
			& 6 & 54.81
			& 4.80 \\
			
			Ours (Gemini) & G
			& \third{3} & \third{0.8646}
			& \best{1} & \best{0.8863}
			& \third{3} & \third{0.5576}
			& \second{2} & \second{87.14}
			& \best{1} & \best{60.03}
			& \best{2.00} \\
			
			\bottomrule
		\end{tabular}%
	}
	
	\par\smallskip
	\begin{minipage}{\textwidth}
		\footnotesize
		\textsuperscript{*}GEPA is a general-purpose evolutionary
		agent framework, used here to refine text-to-image prompts.
		\par
		\textit{Generators:}
		Z = Z-image-turbo~\cite{zimage};
		F = FLUX.1-dev~\cite{flux};
		S = SANA~\cite{sana} and SDXL~\cite{sdxl} series;
		G = Gemini-3.1-Flash-Image;
		Q = Qwen-Image-2.1.
	\end{minipage}
	
	\vspace{-5mm}
\end{table*}

%% file: figures/fig3.tex
\begin{figure*}[t]
	\centering
\includegraphics[width=\linewidth]{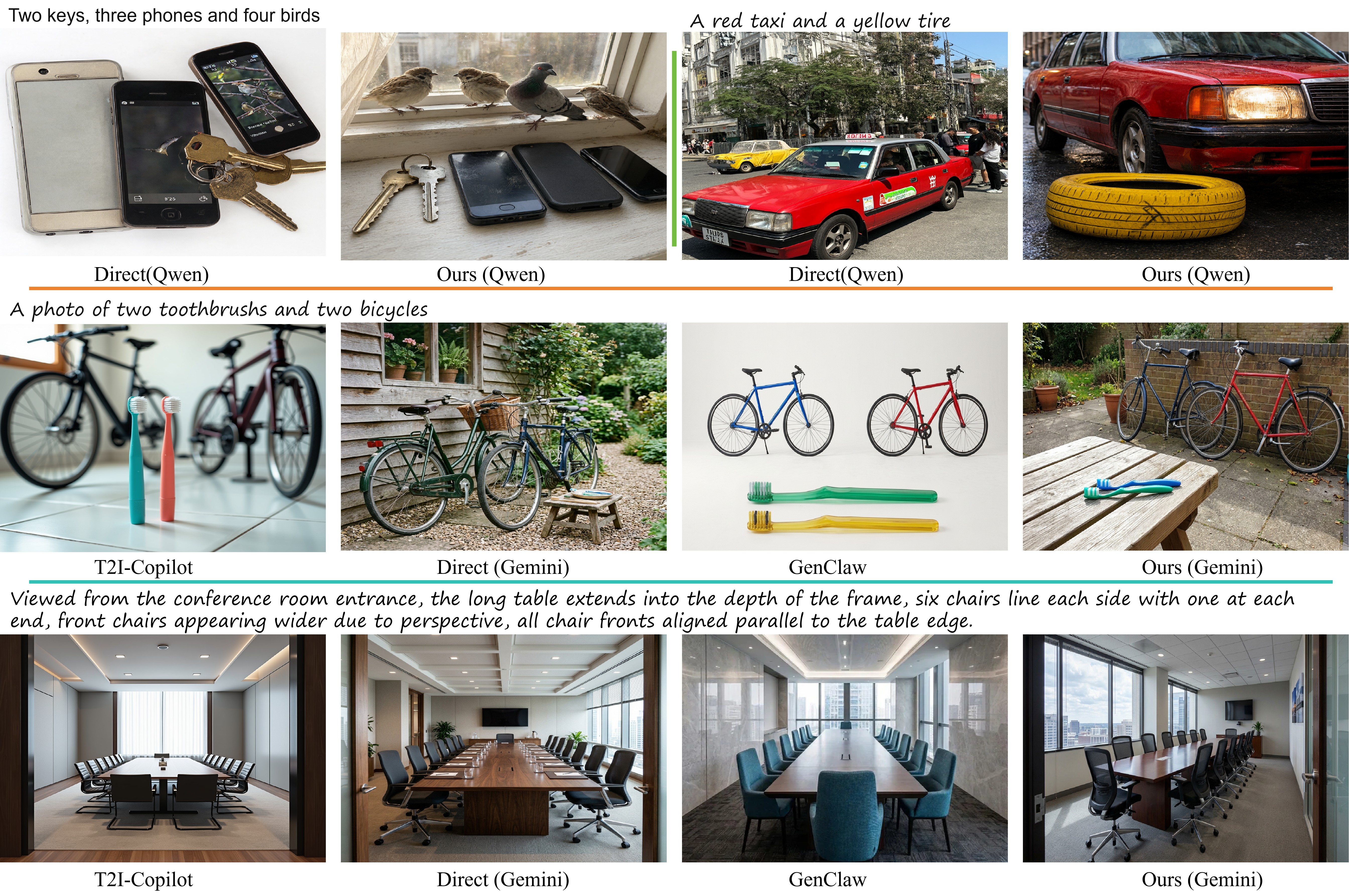}
    \vspace{-6mm}
	\caption{Images produced by different methods for the same prompts.}
	\label{fig:compare}
	\vspace{-4mm}
\end{figure*}

%% file: tables/braille.tex
\begin{table}[t]
	\centering
	\caption{Braille synthesis results on 259 prompts.}
	\label{tab:braille}
	\vspace{-3mm}
	\setlength{\tabcolsep}{3.5pt}
	\renewcommand{\arraystretch}{1.0}
	\begin{tabular}{lccc}
		\toprule
		Method & Gen. & FAIL$\downarrow$ & CER$\downarrow$ \\
		\midrule
		Direct (Qwen)   & {\footnotesize Qwen-Image-2.1} & 182 & 0.9648 \\
		Direct (Gemini) & {\footnotesize Gemini-3.1-Flash-Image} & 18 & 0.9375 \\
		Ours (Braille)  & {\footnotesize Qwen-Image-2.1} & 10 & 0.1781 \\
		\bottomrule
	\end{tabular}
	\vspace{-3mm}
\end{table}

%% file: sec/5_conclusion.tex
\section{Conclusion}
\label{sec:conclusion}

We presented \textbf{Code-as-Agent}, a framework for automatically designing T2I agents by searching over executable programs. Starting from a single image-generation call, a meta-agent iteratively diagnoses failures, revises the program, and evaluates candidate revisions, allowing both agent functionality and control flow to evolve. Across five benchmarks, the resulting agents outperformed hand-crafted workflows and achieved the highest average performance among the evaluated methods. Analysis of the evolved programs further showed that effective T2I agents do not need to rely on predefined tool chains: program-based search can develop targeted capabilities and orchestration strategies suited to the underlying generator.

\vspace{+1mm}
\noindent\textbf{Limitations.}
Evolutionary search depends on reliable evaluation, which is challenging for T2I synthesis. Code-as-Agent mitigates this challenge through single-image profiling, pairwise image comparison, and evaluation over multiple prompts. Nevertheless, VLM judgments can be noisy, and the evaluation set remains limited in size. Noisy judgments may favor revisions with little genuine benefit, while a small evaluation set may lead to overfitting to its prompts. Training an evaluation model specifically for T2I tasks and expanding the evaluation set could help reduce judgment noise and mitigate overfitting to a small set of prompts.

%% file: sec/X_llm_statement.tex
\section*{LLM Usage Statement}

Large language models were used both as components of the proposed system and as writing assistance.

\paragraph{System components.}
Code-as-Agent uses an LLM-based meta-agent (GPT-5.6-Sol) to diagnose failures, revise agent programs, and coordinate evaluation. Depending on their design, the evolved programs may also invoke models for prompt rewriting and image assessment. These model calls are part of the method under study. The models and their roles are described in Sec.~\ref{sec:method} and Sec.~\ref{sec:exp_setup}.

\paragraph{Writing assistance.}
The authors used ChatGPT (GPT-6.1-Sol) to assist with language editing and to improve the clarity and organization of the manuscript. It was not used to generate figures, design or formulate scientific claims. The authors carefully reviewed and verified all technical statements, numerical results, and citations, and take full responsibility for the content and conclusions of this work.

%% file: sec/appendix_body.tex
\twocolumn[{
  \begin{center}
    \vspace*{-1em}
    {\Large\bfseries Appendix to}\\[0.5em]
    {\Large\bfseries ``Code-as-Agent: A Meta-Agent Automatically Evolving}\\[0.2em]
    {\Large\bfseries T2I Agents as Executable Programs''}
    \vspace{1em}
  \end{center}
}]

\appendix

\label{sec:supplementary}
 
\noindent This appendix provides the following materials:
\vspace{+1mm}
\begin{itemize}
	\item[\textbf{\ref{appendix:checklist}}] The diagnosis checklist (please refer to Sec.~\ref{sec:diagnosis} of the main paper);
	\item[\textbf{\ref{appendix:algorithm}}] The meta-agent evolution algorithm (please refer to Sec.~\ref{sec_loop} of the main paper);
	\item[\textbf{\ref{appendix:prompts}}] The experimental setup and evolution prompts (please refer to Sec.~\ref{sec:exp_setup} of the main paper);
	\item[\textbf{\ref{appendix:benchmarks}}] Detailed benchmark results (please refer to Sec.~\ref{sec:exp_main} of the main paper);
	\item[\textbf{\ref{appendix:visualresult}}] Additional visual results (please refer to Sec.~\ref{sec:exp_main} of the main paper);
\end{itemize}

\section{Diagnosis Checklist}
\label{appendix:checklist}

The diagnosis stage uses a fixed checklist to identify factual errors in generated images. Table~\ref{tab:rules} lists the criteria that target prompt requirements that the text-to-image models may fail to satisfy.

\begin{table}[htbp]
	\centering
	\small
\caption{Fixed criteria used to diagnose generated images across validation prompts. A criterion is marked inapplicable when the prompt does not specify the corresponding requirement.}

	\label{tab:rules}
    	\renewcommand{\arraystretch}{1.40}
	\begin{tabular}{@{}lp{0.6\linewidth}@{}}
		\toprule
		Criterion & What is evaluated \\
		\midrule
		Objects & Presence of each requested object \\
		Counts & Exact number of instances of each requested object \\
		Attributes & Correct color, shape, material, and size of each object \\
		Spatial relations & Requested relations, such as left of, above, next to, in front of, and inside \\
		Actions & Requested actions and the objects or people involved \\
		Part--whole relations & Requested parts and their association with the correct objects (\eg, ``the handle of the cup'') \\
		Negation & Absence of explicitly excluded objects or features (\eg, ``no hat'') \\
		Text & Presence and correct spelling of requested text \\
		Visual defects & Extra or missing limbs, fused or distorted objects, broken or repeated textures, severe blur, and visible artifacts \\
		\bottomrule
	\end{tabular}

\end{table}

\section{Evolution Loop Algorithm}
\label{appendix:algorithm}

Algorithm~\ref{alg:evolve} summarizes the evolution loop described in Sec.~\ref{sec_loop}. Its inputs are a seed program $P_1$, a validation set $\mathcal{D}_{\mathrm{val}}$, a fixed rule set $\mathcal{R}$, and an iteration budget $K_{\max}$. The algorithm maintains the current program $P$, its diagnosis report $D$, and an evolution memory $\mathcal{M}$, which is initially empty. After a number of $A_{\max}$ consecutive candidate rejections, the diagnosis is refreshed. The revision step consults $\mathcal{M}$ to avoid repeating unsuccessful attempts to address a diagnosed issue.

\SetKwComment{tcp}{// }{}
\begin{algorithm}[t]
	\caption{Meta-agent of Code-as-Agent}
	\label{alg:evolve}
	
	\KwIn{Seed program $P_1$; validation set $\mathcal{D}_{\mathrm{val}}$; rule set $\mathcal{R}$;
		iteration budget $K_{\max}$; refresh interval $A_{\max}$;
		margin $\delta$}
	\KwOut{Selected program $P^\star$}
	
	$P\leftarrow P_1$;\quad $D\leftarrow\emptyset$;\quad
	$\mathcal{M}\leftarrow\emptyset$;\quad
	$n_{\mathrm{rej}}\leftarrow 0$\;
	
	\For{$k\leftarrow 1$ \KwTo $K_{\max}$}{
		
		\tcp{Diagnosis}
		\If{$D=\emptyset$ or $n_{\mathrm{rej}}\geq A_{\max}$}{
			$D\leftarrow\operatorname{diagnose}
			(P,\mathcal{D}_{\mathrm{val}},\mathcal{R})$\;
			$n_{\mathrm{rej}}\leftarrow 0$\;
		}
		
		\tcp{Revision}
		$\widetilde{P}_k\leftarrow
		\operatorname{revise}(P,D,\mathcal{M})$\;
		
		\tcp{Evaluation}
		$accept\leftarrow\textbf{false}$\;
		\If{$\operatorname{syntaxcheck}(\widetilde{P}_k,\mathcal{D}_{\mathrm{val}})$}{
			$resolved\leftarrow\operatorname{check1}(\widetilde{P}_k,D,\mathcal{D}_{\mathrm{val}})$\;
			\If{$resolved$}{
				$(w,\ell)\leftarrow
				\operatorname{check2}
				(\widetilde{P}_k,P,\mathcal{D}_{\mathrm{val}})$\;
				$accept\leftarrow(w>\ell+\delta)$\;
			}
		}
		
		$\mathcal{M}\leftarrow\mathcal{M}\cup
		\{\langle P,D,\widetilde{P}_k,accept\rangle\}$\;
		
		\eIf{$accept$}{
			$P\leftarrow\widetilde{P}_k$;\quad
			$D\leftarrow\emptyset$;\quad
			$n_{\mathrm{rej}}\leftarrow 0$\;
		}{
			$n_{\mathrm{rej}}\leftarrow n_{\mathrm{rej}}+1$\;
		}
	}
	
	$P^\star\leftarrow P$\;
	\textbf{return} $P^\star$\;
	
\end{algorithm}

\section{Experimental Setup}
\label{appendix:prompts}

We use GPT-5.6-sol to construct the validation set $\mathcal{D}_{\mathrm{val}}$, generating 100 prompts in the styles of five benchmarks (20 per benchmark). We set the iteration budget to $K_{\max}=500$ and refresh the diagnosis after $A_{\max}=5$ consecutive rejected revisions. A complete evolution run requires approximately 4,000 GPU-hours (NVIDIA A800) with Qwen-Image-2.1 and 250 hours with Gemini 3.1 Flash Image.

We provide the prompts used at each stage of the evolution loop. The diagnosis prompts are as follows.

\begin{lstlisting}[style=agentprompt]
You are an evaluator of text-to-image generation. Given a text prompt and one generated image, assess how well the image satisfies the prompt on each of the nine aspects below.

For each aspect, return exactly one of:
- "OK": The relevant requirement is visibly satisfied.
- "FAIL: <short symptom>": The image clearly violates the requirement. State the visible mismatch in one short clause.
- "NA": The prompt specifies no requirement for this aspect.

Assess only requirements stated or directly implied by the prompt. Do not infer additional requirements. If the image is ambiguous, do not mark an aspect as FAIL unless the mismatch is clear.

Aspects:
- "objects": Whether the requested objects are present.
- "counts": Whether explicitly requested numbers of objects are correct.
- "attributes": Whether requested colors, shapes, materials, and sizes belong to the correct objects.
- "spatial": Whether requested spatial relationships are correct.
- "actions": Whether requested actions are depicted with the correct participants.
- "part_whole": Whether requested parts belong to the correct objects.
- "negation": Whether explicitly excluded objects or features are absent.
- "text": Whether requested visible text is present and spelled correctly.
- "defects": Whether the image has visible generation defects, such as distorted objects, anatomical errors, artifacts, or severe blur. Use "OK" if no such defects are apparent; otherwise use "FAIL: <short symptom>".

Return only a valid JSON object. The "aspects" object must contain all nine keys, and "summary" must be a one-line overall judgment. Do not include Markdown or any text outside the JSON object.

Example:
{
	"aspects": {
		"objects": "OK",
		"counts": "FAIL: four oranges shown instead of three",
		"attributes": "NA",
		"spatial": "NA",
		"actions": "NA",
		"part_whole": "NA",
		"negation": "NA",
		"text": "NA",
		"defects": "OK"
	},
	"summary": "The image mostly follows the prompt, but it shows four oranges instead of three."
}

Prompt: <...>
Image: <...>
\end{lstlisting}

In the revision stage, we first use the following prompts to identify the primary problem.

\begin{lstlisting}[style=agentprompt]
You are analyzing the quality of images generated by the current version of T2IAgent. Identify the single most important problem to address in the next revision.
	
Use the diagnosis reports below as your primary evidence. Consider both the severity of each problem and how often it occurs across	images. Select one concrete problem; do not combine unrelated problems. Count an image as affected only when its report provides evidence for that problem. The denominator is the number of images covered by the reports.

Return exactly one valid JSON object with the following structure:
{
	"primary": {
		"aspect": "counts",
		"description": "3 of 10 images show an incorrect object count (30%)."
	}
}
	
The "aspect" value must be one of: "objects", "counts", "attributes", "spatial", "actions", "part_whole", "negation",	"text", or "defects". The description must identify the concrete problem and state its frequency when supported by the reports. Return no text outside the JSON object.

Diagnosis Reports: <...>
\end{lstlisting}

We then use the following prompts to revise the code.

\begin{lstlisting}[style=agentprompt]
You are a senior researcher in text-to-image generation. Improve the current T2IAgent through one targeted code revision. The revision must address the primary problem, have a clear causal rationale, and avoid repeating unsuccessful changes documented in the revision history.
	
# Code Contract
def T2IAgent(prompt: str) -> str
T2IAgent receives a raw text prompt and returns the path to one final image. It may generate or edit intermediate images. Helper functions, classes, constants, and control flow are allowed, but T2IAgent must remain defined and callable by the runtime.
	
# Available Primitives
The following primitives are already available; no import is needed.

- call_visual_llm(instruction, image=None) -> str
Without image, it returns a text response to the instruction. With image=<path>, it answers questions about that image. Its return value is a string: use its text content, not its object representation.
	
- generate_image(prompt, image=None, output_path='', numinferencesteps=40, width=1024, height=1024, truecfgscale=1.0, negativeprompt='') -> str
Without image, it generates an image from text. With image=<single image path>, it edits that image and returns a new image path; the input image is not overwritten. Calls to either primitive are unrestricted. The generation defaults are numinferencesteps=40, width=height=1024, and truecfgscale=1.0. A non-empty negativeprompt enables CFG.
 
# Libraries and Runtime
The Python standard library and PIL, NumPy, OpenCV, and scikit-image packages are available. Modules that access the operating system, spawn processes, or open sockets are blocked (e.g., os, sys, subprocess, socket, ctypes, pickle, importlib).
	
# Revision Task
Consider plausible changes to arguments, processing stages, control flow, or implementation complexity. Compare candidate changes against the primary problem and revision history. Select the single change with the clearest expected benefit. Do not introduce unrelated changes or repeat a previously unsuccessful approach without a substantive difference.

# Edit Constraints
Submit exactly one operation: "add", "delete", or "modify". It must affect one contiguous range of lines in the current program. The resulting code must be valid Python, must still define T2IAgent, and must call generate_image(...) from within T2IAgent. Current-program lines are labeled as "L12| code". The label is not part of the code. Use these labels for start and end; both line numbers are 1-based and inclusive.
	
- "modify": replace lines start through end with replace.
- "delete": remove lines start through end; replace must be "".
- "add": insert replace after an existing line; set start=end to that line's number.
	
For every operation, expect must be the complete code content of line start, copied exactly as shown to the right of "|",	including indentation but excluding the line-number prefix. Use only the Current Program to determine line numbers and expect; code in the revision history is not line-numbered. replace must contain code only, without line-number prefixes. Change a complete semantic unit where feasible. Do not submit a no-op or make additional edits outside the specified range.
	
# Output
Return only one valid JSON object, with no Markdown or text outside it:
{
	"problem": "Primary problem and its aspect",
	"op": "modify",
	"start": 12,
	"end": 15,
	"expect": "exact content of line 12",
	"reason": "Why this change should address the problem and how it differs from relevant failed attempts"
}
	
Primary Problem: <...>
Revision History: <...>
Current Program: <...>
\end{lstlisting}

In the evaluation stage, we use the following prompts for \textbf{Check1}.
\begin{lstlisting}[style=agentprompt]
You are evaluating whether a candidate revision has addressed the primary problem identified before the revision.
	
You are given:
- PRIMARY: the previously diagnosed primary problem.
- BEFORE: diagnosis reports for images generated by the previous program.
- AFTER: diagnosis reports for images generated by the candidate program.
	
Compare the BEFORE and AFTER reports with respect to the specific problem described in PRIMARY. Consider both whether the problem still appears and whether the candidate introduces similar failures elsewhere. Use the reports as evidence; do not assume that every failure under the same aspect refers to the same problem.
	
Decide whether the primary problem has been meaningfully addressed. If the reports do not provide sufficient evidence to establish this, set "solved" to false and explain the uncertainty.
	
Return only one valid JSON object:
{
	"solved": true,
	"reason": "One concise sentence explaining the judgment based on the reports."
}
	
Primary Problem: <...>
Before Reports: <...>
After Reports: <...>
\end{lstlisting}

The following prompts are used for \textbf{Check2}.
\begin{lstlisting}[style=agentprompt]
You are evaluating text-to-image fidelity. Compare each generated image with the prompt that produced it.
	
The supplied image has two rows. Each row contains a LEFT panel and a RIGHT panel. Treat the rows as independent comparisons: for each row, decide which panel better matches the prompt. The two rows may receive the same or different verdicts.
	
For each row, examine the prompt-relevant aspects: requested objects, exact counts, attributes and their assignment to objects, spatial relations, actions and interactions, part-whole relations and comparisons, exclusions, and in-image text. Also note visible generation defects that affect the depicted content.
	
Base the verdict primarily on fidelity to the prompt. Give substantial weight to missing or extra objects, wrong counts, forbidden content, and attributes assigned to the wrong objects. Do not prefer a panel merely because it is more aesthetically pleasing or detailed. When prompt fidelity is comparable, visible generation defects may decide the comparison.
	
Choose "Left" or "Right" when there is a discernible difference relevant to the judgment, even if both panels have errors. Choose "Equal" only when neither panel has a reliably identifiable advantage. Do not use panel position or row number as evidence.
	
Return exactly one valid JSON object with:
- "differences": a list of short statements describing the differences relevant to your verdicts. Each statement should name the aspect and identify the applicable row and panels. Omit aspects with no relevant difference.
- "results": exactly two values, one for Row 1 and one for Row 2. Each must be "Left", "Right", or "Equal".
- "reasons": exactly two short explanations, aligned with"results" and supported by "differences".
Return no Markdown or other text outside the JSON object.
{
	"differences": [
	"Row 1: Left shows three apples in the bowl; Right shows four.",
	"Row 2: Left shows red apples in a blue bowl; Right shows blue apples in a red bowl."
	],
	"results": ["Left", "Left"],
	"reasons": [
	"Left matches the requested number of apples.",
	"Left assigns the requested colors to the correct objects."
	]
}

Prompt: <...>
Image: <...>
\end{lstlisting}

\input{appendix/details}

\section{Benchmark Details}
\label{appendix:benchmarks}

Tables~\ref{tab:sub_tifa}, \ref{tab:sub_genai}, \ref{tab:sub_compbench}, \ref{tab:sub_geneval}, and \ref{tab:sub_qib} report sub-metric results for TIFA~\cite{tifa}, GenAI-Bench~\cite{genai}, T2I-CompBench~\cite{t2icompbench}, GenEval++~\cite{geneval++}, and Qwen-Image-Bench~\cite{qib}, respectively. Code-as-Agent (Gemini) ranks among the top three methods on most sub-metrics.

\input{appendix/figs}

\section{Additional Visual Results}
\label{appendix:visualresult}

Figures~\ref{fig:ourgemini} and \ref{fig:ourqwen} show additional examples generated by Code-as-Agent with Gemini and Qwen, respectively, across a range of image aspect ratios and styles. The corresponding prompts are listed below in figure order:
\begin{enumerate}
	\setlength{\itemsep}{2pt}
	\item \emph{``An elderly fisherman wearing a weathered woven straw hat stands on a wooden dock in late golden hour. The sun sits low and directly behind him, so his face falls into soft warm shadow and only the edge of the straw brim and the line of his shoulders catch a thin golden rim of backlight; the whole scene is bathed in warm amber light under a warm amber sky. Deep wrinkles and sun-tanned skin with visible pores read inside the shadowed face. Behind him the turquoise sea is thrown far out of focus into soft turquoise bokeh --- colour and light only, no visible waves, no boats, no far shore.''}
	\item \emph{``A long kitchen counter in a bright Scandinavian home. LEFT: a wooden cutting board with a chef's knife and a copper kettle. CENTER: a gas hob with a cast-iron pan. RIGHT: a row of copper pots hanging on a rail above a white farmhouse sink. Morning daylight from a large window on the left casts long soft shadows across the countertop. Real wood grain, brushed steel, ceramic tile texture. Rich natural color.''}
	\item \emph{``A long reading room in an old university library, seen side-on from eye level so the whole room reads as a horizontal band. ONE continuous oak table runs straight across the frame from the left edge to the right edge, parallel to the picture plane and close to the viewer, its full length visible in a single sweep; no table recedes into the depth and no second row of tables stands behind it. Brass reading lamps sit evenly spaced along that table, tall arched windows line the far wall behind it. Completely empty of people, every chair pushed in, dust visible in slanting afternoon light. Warm wood tones, realistic paper and leather textures.''}
	\item \emph{``A fluffy orange tabby cat sitting upright on a weathered wooden windowsill of an old bookshop, its tail curled tightly around its front paws with the tip wrapped over them. Late afternoon light rakes across worn book spines stacked beside it. On the glass pane beside the cat, a small hand-painted enamel sign reads exactly: BOOKS --- capital B, O, O, K, S, five plain white letters, slightly chipped, on a dark enamel plate. The street beyond the glass falls softly out of focus. Natural window light, fine dust motes, realistic fur detail, muted warm color grade.''}
	\item \emph{``A narrow alley in a rainy city at night. Wet asphalt mirroring magenta and cyan neon signage: strong cyan signage on the left wall and strong magenta on the right, both reflected in the wet ground so the pavement carries two distinct colour pools. A lone figure with a clear umbrella walks away from the camera. Steam rises from a street vent. Realistic wet reflections, deep blacks with saturated magenta and cyan highlights.''}
	\item \emph{``A real workshop. LEFT THIRD: a sleek white humanoid robot with a dark visor sits at a wooden desk, its articulated fingers typing on a mechanical keyboard; an open laptop in front of it glows with dense green source code. CENTER AND RIGHT: the code does not stay on the screen --- a continuous thin stream of thousands of tiny luminous green characters lifts off the screen and flows upward into the air, still visibly connected to the laptop. Those characters assemble in mid-air into huge three-dimensional floating words, spelling exactly: Code-as-Agent, capital C, lowercase ode, hyphen, lowercase as, hyphen, capital A, lowercase gent. Each letter is a fine lattice of hundreds of tiny two-to-three-pixel code glyphs, like six-point type magnified a hundred times, so every letter looks woven from thread-like type with visible gaps between the glyphs, softly self-illuminated and slowly drifting. At the bottom centre of the floating word, a small white paper slip with faint handwriting is being drawn up into the letters; at the right edge the same paper slip emerges already transformed into a glossy photograph of a mountain lake, the photo still trailing a few green characters. Warm desk lamp on the left, cool green glow in the centre, dark workshop background with soft haze, volumetric light.''}
	\item \emph{``A steaming bowl of tonkotsu ramen on a dark wooden counter. A halved soft-boiled egg, folded slices of chashu pork draped over one another, a nori sheet, chopped scallions, visible steam rising through a single warm shaft of side light, glistening broth surface. Only the front rim of the bowl, the egg and the pork are sharp; the far edge of the bowl and the background fall into soft darkness. Rich warm highlights, dark background.''}
	\item \emph{``At blue hour, a dense modern skyline seen from a drone, thousands of lit windows, a river winding through the centre reflecting the towers, thin haze near the horizon. Glass-smooth water with no visible ripples or wave texture, realistic city glow.''}
	\item \emph{``A red fox standing alert on fresh snow in a birch forest at dawn. The low sun sits directly behind the animal, rimming every strand of its winter coat in warm gold, while the body itself reads as a near-silhouette --- the lit side no more than a thin gold edge, the torso and head sunk in deep shadow; breath fogs in the freezing air as a visible white plume from the muzzle, one ear turned. Bare birches dissolve into luminous haze behind, snow crust catching sparkles.''}
	\item \emph{``Oil painting on stretched linen of a classical Dutch still life: a hand-thrown dark clay jug, exactly two lemon halves with their cut sides turned toward the viewer, and a crumpled linen cloth on a scrubbed wooden table, lit by a single hard light from a narrow window at upper left. The table holds only these three things --- the jug, the two lemon halves and the cloth; there is no whole fruit, no third half and no other citrus anywhere in the picture. Everything outside the light sinks into deep glazed shadow. Thick impasto builds the clay shoulder's high light, wet-on-wet blending carries the lemon pulp, visible brushstrokes, and a fine network of hairline craquelure cracking across the dark background and over the jug's shoulder. Warm umber, ochre and olive palette, varnish depth.''}
	\item \emph{``Loose watercolor painting on cold-press paper of a corner cafe in an old European town on a quiet morning. Wet-on-wet washes carry the daylight and the plaster facade; small round tables, wicker chairs and one waiter are suggested with a few confident ink lines; a bicycle leans against the wall. No lettering, no shop sign, no readable text anywhere in the picture. Granulation and blooms where ochre meets cobalt, untouched white paper reading as sunlight, crisp brush edges against soft washes, visible paper texture.''}
	\item \emph{``Graphite pencil drawing on textured drawing paper of a small vintage wind-up tin robot standing on a weathered windowsill, facing the rain-streaked glass. Cross-hatched shading builds the robot's cylindrical body, the riveted seams, the jointed arms and the small key at its back; its one round lens eye holds a single hard specular highlight. Fine parallel hatching describes the window frame and the rain running down the pane. Deep graphite blacks sit behind the robot, while the world outside the glass stays a pale bright grey --- an overcast daylight beyond the window, no black areas outside the pane. Hand-drawn throughout: visible pencil strokes, smudged graphite for the atmosphere, paper tooth showing through the lighter areas, no colour anywhere.''}
	\item \emph{``Cel-shaded illustration of a dragonfly resting on a blade of grass at dawn, anime art style. Clean black line work defines the wings, thorax and the segmented abdomen; flat colour fills with a single hard-edged shadow tone per surface; the compound eyes are rendered as glossy curved highlights; dew drops read as simple bright ellipses; the grass blade is reduced to two or three single confident brush strokes. Saturated teal and amber against a soft gradient sky, dramatic rim light along the wing edges, crisp cel boundaries with no soft shading except in the distant background haze.''}
	\item \emph{``Copperplate etching with aquatint of a worn 1970s rangefinder camera resting on a wooden desk, seen from a three-quarter top-down view. Fine cross-hatched lines, densely and regularly engraved with a burin, describe the chrome edges and the leatherette grain; fine aquatint grain fills the sky and builds the shadow beneath the body and the coiled strap; the lens element is left nearly blank for one hard specular highlight. Sepia-black ink on warm cream laid paper, visible plate mark, slight ink variability from hand-pulling, restrained but unmistakably engraved hatching.''}
	\item \emph{``A white ceramic cup of black coffee on a dark slate surface, a sprig of dried lavender lying beside it. One hard key light from the upper left with a broad soft fill: the glaze carries a crisp specular streak, and the coffee surface holds a single soft rectangular window reflection --- the bright shape of a window clearly readable on the dark liquid. Thin steam rises and catches the light. A seamless charcoal backdrop falls off into black and a subtle rim light separates the cup's lip from the shadow. True-to-life texture: a delicate network of fine crazing, hairline cracks, running across the glaze; individual dried buds on the lavender stems; faint dust; neutral colour.''}
	\item \emph{``Pixel art landscape in a classic 16-bit adventure game style, wide panoramic view. Layered mountain ranges receding into atmospheric haze, a winding river cutting through a dense pixel forest, small clusters of trees in varied greens, a wooden bridge crossing the water, tiny birds as two-pixel silhouettes in the sky --- each bird exactly one dark pixel pair, never larger, a few cottages with warm lit windows. Limited palette of about 24 colours, deliberate dithering for gradients, crisp nearest-neighbor pixels, no anti-aliasing. Retro game aesthetic, dense detail packed into the pixel grid.''}
	\item \emph{``Ink wash painting on rice paper of a Chinese Jiangnan water town at dusk, wide panoramic composition. Wet ink washes build the whitewashed walls and dark tiled eaves in graded greys; a stone arch bridge spans the canal in dry-brush texture; willow branches trail down in loose calligraphic strokes; a few wooden sampans are moored along the bank; red paper lanterns provide the only spot of colour. Ink bleeds and pools into the paper, density varying from dense black to pale wash, with deliberate empty space left as mist between the roofs.''}
\end{enumerate}

\vspace{+1mm}
Figure~\ref{fig:braille} further compares Direct (Qwen), Direct (Gemini), and Code-as-Agent (Braille) on braille image generation. Direct (Qwen) renders ordinary text instead of braille, while Direct (Gemini) produces braille-like dot patterns, which are however invalid braille characters. Code-as-Agent (Braille) correctly renders the requested string \emph{``code-as-agent''} in braille.

%% file: appendix/details.tex
\begin{table*}[t]
	\centering
	\caption{Sub-item results on TIFA. The top three results are marked in
		\best{bold red}, \second{underlined blue}, and
		\third{italic green}, respectively.
		Lower ranks and higher scores are better.}
	\vspace{-2mm}
	\label{tab:sub_tifa}
\small
\setlength{\tabcolsep}{2.5pt}
	\renewcommand{\arraystretch}{1.10}
	\resizebox{\linewidth}{!}{%
	\begin{tabular}{@{}ll *{14}{r}@{}}
		\toprule
		Method & Gen.
		& Object & \makecell{Animal/\\Human} & Attr. & Activity & Spatial & Location
		& Color & Count & Food & Material & Other & Shape
		& \makecell{Rank$\downarrow$} & \makecell{Overall$\uparrow$} \\
		\midrule
		\rowcolor{gray!12} \multicolumn{16}{@{}l}{\textit{(a) Direct Generation}} \\
		\addlinespace[2pt]
		Direct (Qwen) & Q
		& 0.846 & 0.833 & 0.811 & 0.836 & 0.820 & 0.868 & 0.885
		& 0.851 & 0.846 & 0.894 & 0.807 & 0.827
		& 12 & 0.8373 \\
		Direct (Gemini) & G
		& \best{0.884} & \best{0.882} & \best{0.856} & \best{0.885} & \second{0.858} & \second{0.905} & \third{0.907}
		& \second{0.895} & 0.889 & \best{0.908} & \best{0.878} & 0.878
		& \second{2} & \second{0.8850} \\
		\addlinespace[5pt]
		\rowcolor{gray!12} \multicolumn{16}{@{}l}{\textit{(b) T2I Agents}} \\
		\addlinespace[2pt]
		VisualPrompter & F
		& 0.866 & 0.859 & 0.827 & 0.861 & 0.841 & 0.889 & 0.892
		& 0.881 & 0.880 & 0.895 & 0.825 & 0.832
		& 10 & 0.8614 \\
		T2I-Copilot & F
		& 0.868 & 0.861 & 0.840 & 0.862 & 0.848 & 0.887 & 0.891
		& 0.880 & 0.886 & 0.874 & 0.854 & 0.830
		& 9 & 0.8681 \\
		Gen-Searcher & Q
		& 0.857 & 0.853 & 0.828 & 0.850 & 0.836 & 0.874 & 0.889
		& 0.867 & 0.857 & 0.868 & 0.842 & 0.848
		& 11 & 0.8567 \\
		OctoT2I & S
		& \third{0.878} & 0.877 & 0.842 & 0.877 & 0.842 & 0.897 & 0.904
		& 0.893 & \third{0.890} & 0.903 & 0.859 & \best{0.901}
		& 5 & 0.8768 \\
		GEMS & Z
		& 0.869 & 0.868 & 0.834 & 0.868 & 0.834 & 0.885 & 0.897
		& 0.881 & 0.888 & \second{0.906} & 0.865 & 0.869
		& 7 & 0.8720 \\
		Qwen-PE & Q
		& 0.874 & 0.875 & \third{0.848} & 0.873 & \third{0.852} & 0.894 & 0.900
		& 0.890 & \third{0.890} & 0.870 & 0.858 & \second{0.888}
		& 6 & 0.8759 \\
		GenClaw & G
		& 0.875 & 0.875 & \third{0.848} & \third{0.879} & 0.843 & 0.900 & \second{0.908}
		& \third{0.894} & 0.883 & 0.901 & 0.849 & 0.872
		& 4 & 0.8779 \\
		\addlinespace[5pt]
		\rowcolor{gray!12} \multicolumn{16}{@{}l}{\textit{(c) Evolutionary Prompt Optimization}} \\
		\addlinespace[2pt]
		GEPA\textsuperscript{*} & Q
		& 0.869 & 0.863 & 0.841 & 0.866 & 0.851 & 0.889 & 0.897
		& 0.887 & 0.872 & 0.885 & 0.856 & 0.855
		& 8 & 0.8690 \\
		\midrule
		\rowcolor{gray!12} \multicolumn{16}{@{}l}{\textit{(d) Ours}} \\
		\addlinespace[2pt]
		Ours (Qwen) & Q
		& \second{0.881} & \third{0.879} & \second{0.850} & 0.877 & 0.849 & \third{0.901} & \best{0.910}
		& 0.890 & \second{0.895} & 0.904 & \second{0.876} & 0.869
		& \third{3} & \third{0.8803} \\
		Ours (Gemini) & G
		& \best{0.884} & \second{0.880} & \best{0.856} & \second{0.881} & \best{0.859} & \best{0.907} & \second{0.908}
		& \best{0.901} & \best{0.901} & \third{0.905} & \third{0.870} & \third{0.885}
		& \best{1} & \best{0.8863} \\
		\bottomrule
	\end{tabular}
	}
\end{table*}

\begin{table*}[t]
	\centering
	\caption{Sub-item results on GenAI-Bench. The top three results are marked in
		\best{bold red}, \second{underlined blue}, and
		\third{italic green}, respectively.
		Lower ranks and higher scores are better.}
	\vspace{-2mm}
	\label{tab:sub_genai}
\small
\setlength{\tabcolsep}{2.5pt}
	\renewcommand{\arraystretch}{1.10}
	\resizebox{\linewidth}{!}{%
	\begin{tabular}{ll *{13}{r}}
		\toprule
		& & \multicolumn{6}{c}{Basic Compositions} & \multicolumn{5}{c}{Advanced Compositions} & & \\
		\cmidrule(lr){3-8}\cmidrule(lr){9-13}
		Method & Gen.
		& Object & Attr. & Scene & Spa. Rel. & Act. Rel. & Part Rel.
		& Count & Comp. & Diff. & Neg. & Univ.
		& \makecell{Rank$\downarrow$} & \makecell{Overall$\uparrow$} \\
		\midrule
		\rowcolor{gray!12} \multicolumn{15}{l}{\textit{(a): Direct Generation}} \\
		\addlinespace[2pt]
		Direct (Qwen) & Q & 0.864 & 0.879 & 0.884 & 0.875 & 0.863 & 0.885 & 0.766 & 0.749 & 0.783 & 0.500 & 0.711 & 12 & 0.7617 \\
		Direct (Gemini) & G & \best{0.932} & \second{0.935} & \second{0.941} & \second{0.937} & \third{0.928} & \best{0.943} & \second{0.872} & \best{0.826} & \best{0.873} & \second{0.734} & \second{0.810} & \second{2} & \second{0.8696} \\
		\addlinespace[5pt]
		\rowcolor{gray!12} \multicolumn{15}{l}{\textit{(b): T2I Agents}} \\
		\addlinespace[2pt]
		VisualPrompter & F & 0.878 & 0.886 & 0.888 & 0.882 & 0.872 & 0.886 & 0.770 & 0.743 & 0.791 & 0.534 & 0.719 & 11 & 0.7750 \\
		T2I-Copilot & F & 0.867 & 0.891 & 0.908 & 0.886 & 0.886 & 0.890 & 0.817 & 0.772 & 0.797 & 0.669 & 0.758 & 7 & 0.8128 \\
		Gen-Searcher & Q & 0.834 & 0.843 & 0.873 & 0.858 & 0.842 & 0.832 & 0.795 & 0.761 & 0.801 & 0.656 & 0.721 & 10 & 0.7871 \\
		OctoT2I & S & 0.915 & 0.902 & 0.902 & 0.906 & 0.891 & 0.902 & 0.806 & 0.779 & 0.817 & 0.516 & 0.733 & 9 & 0.7929 \\
		GEMS & Z & 0.903 & 0.912 & 0.916 & 0.914 & 0.906 & 0.921 & 0.843 & 0.811 & 0.852 & 0.602 & 0.786 & 6 & 0.8243 \\
		Qwen-PE & Q & \third{0.927} & 0.924 & 0.927 & 0.924 & 0.920 & 0.928 & 0.854 & 0.803 & 0.850 & 0.724 & \third{0.803} & 5 & 0.8551 \\
		GenClaw & G & 0.926 & \best{0.938} & \best{0.942} & \best{0.940} & \best{0.933} & \third{0.937} & \best{0.879} & \second{0.824} & \second{0.870} & \best{0.753} & \best{0.813} & \best{1} & \best{0.8746} \\
		\addlinespace[5pt]
		\rowcolor{gray!12} \multicolumn{15}{l}{\textit{(c): Evolutionary Prompt Optimization}} \\
		\addlinespace[2pt]
		GEPA\textsuperscript{*} & Q & 0.914 & 0.906 & 0.908 & 0.908 & 0.898 & 0.908 & 0.816 & 0.779 & 0.815 & 0.584 & 0.750 & 8 & 0.8103 \\
		\midrule
		\rowcolor{gray!12} \multicolumn{15}{l}{\textit{(d): Ours}} \\
		\addlinespace[2pt]
		Ours (Qwen) & Q & 0.922 & 0.928 & 0.935 & 0.928 & 0.924 & 0.931 & 0.856 & 0.810 & 0.859 & \third{0.726} & 0.787 & 4 & 0.8580 \\
		Ours (Gemini) & G & \second{0.928} & \third{0.933} & 0.933 & \second{0.937} & \second{0.929} & \second{0.938} & \third{0.867} & \third{0.820} & \third{0.862} & 0.723 & \second{0.810} & \third{3} & \third{0.8646} \\
		\bottomrule
	\end{tabular}
	}
\end{table*}

\begin{table*}[t]
	\centering
	\caption{Sub-item results on T2I-CompBench. The top three results are marked in
		\best{bold red}, \second{underlined blue}, and
		\third{italic green}, respectively.
		Lower ranks and higher scores are better.}
	\vspace{-2mm}
	\label{tab:sub_compbench}
\small
\setlength{\tabcolsep}{2.5pt}
	\renewcommand{\arraystretch}{1.10}
	\begin{tabular}{@{}ll *{10}{r}@{}}
		\toprule
		Method & Gen.
		& Color & Shape & Texture & Spatial & \makecell{3D\\Spatial} & Non-spatial
		& Numeracy & Complex
		& \makecell{Rank$\downarrow$} & \makecell{Overall$\uparrow$} \\
		\midrule
		\rowcolor{gray!12} \multicolumn{12}{@{}l}{\textit{(a) Direct Generation}} \\
		\addlinespace[2pt]
		Direct (Qwen) & Q
		& 0.647 & 0.460 & 0.674 & 0.208 & 0.328 & 0.305 & 0.530 & 0.409
		& 12 & 0.4452 \\
		Direct (Gemini) & G
		& \second{0.856} & 0.608 & 0.719 & 0.442 & 0.390 & 0.305 & 0.615 & 0.420
		& 8 & 0.5443 \\
		\addlinespace[5pt]
		\rowcolor{gray!12} \multicolumn{12}{@{}l}{\textit{(b) T2I Agents}} \\
		\addlinespace[2pt]
		VisualPrompter & F
		& 0.778 & 0.550 & 0.683 & 0.392 & \third{0.419} & 0.306 & 0.620 & 0.416
		& 10 & 0.5205 \\
		T2I-Copilot & F
		& 0.784 & 0.569 & 0.713 & 0.356 & 0.418 & 0.304 & 0.616 & \second{0.430}
		& 9 & 0.5238 \\
		Gen-Searcher & Q
		& 0.692 & 0.518 & 0.600 & 0.291 & 0.308 & 0.297 & 0.504 & 0.359
		& 11 & 0.4463 \\
		OctoT2I & S
		& \third{0.843} & \second{0.623} & \third{0.731} & \best{0.572} & 0.392 & \best{0.319} & 0.675 & \third{0.425}
		& \second{2} & \second{0.5725} \\
		GEMS & Z
		& 0.839 & 0.588 & \second{0.735} & 0.462 & 0.407 & 0.291 & \best{0.719} & 0.416
		& 4 & 0.5571 \\
		Qwen-PE & Q
		& 0.792 & 0.576 & 0.700 & \second{0.523} & \best{0.433} & 0.306 & \third{0.681} & 0.404
		& 7 & 0.5519 \\
		GenClaw & G
		& 0.838 & 0.592 & 0.719 & \third{0.494} & 0.391 & 0.303 & \second{0.687} & 0.415
		& 5 & 0.5549 \\
		\addlinespace[5pt]
		\rowcolor{gray!12} \multicolumn{12}{@{}l}{\textit{(c) Evolutionary Prompt Optimization}} \\
		\addlinespace[2pt]
		GEPA\textsuperscript{*} & Q
		& 0.836 & \best{0.846} & 0.724 & 0.484 & \second{0.425} & 0.308 & 0.633 & 0.423
		& \best{1} & \best{0.5849} \\
		\midrule
		\rowcolor{gray!12} \multicolumn{12}{@{}l}{\textit{(d) Ours}} \\
		\addlinespace[2pt]
		Ours (Qwen) & Q
		& 0.839 & 0.614 & \best{0.738} & 0.446 & 0.401 & \second{0.310} & 0.675 & 0.397
		& 6 & 0.5525 \\
		Ours (Gemini) & G
		& \best{0.859} & \third{0.616} & 0.724 & 0.477 & 0.409 & \third{0.309} & 0.636 & \best{0.432}
		& \third{3} & \third{0.5576} \\
		\bottomrule
	\end{tabular}
\end{table*}

\begin{table*}[t]
	\centering
	\caption{Sub-item results on GenEval++. The top three results are marked in
		\best{bold red}, \second{underlined blue}, and
		\third{italic green}, respectively.
		Lower ranks and higher scores are better.}
	\vspace{-2mm}
	\label{tab:sub_geneval}
\small
\setlength{\tabcolsep}{2.5pt}
	\renewcommand{\arraystretch}{1.10}
	\begin{tabular}{ll *{9}{r}}
		\toprule
		Method & Gen. & Color & Count & \makecell{Color/\\Count} & \makecell{Color/\\Pos} & \makecell{Pos/\\Count} & \makecell{Pos/\\Size} & Multi-Count & \makecell{Rank$\downarrow$} & \makecell{Overall$\uparrow$} \\
		\midrule
		\rowcolor{gray!12} \multicolumn{11}{l}{\textit{(a): Direct Generation}} \\
		\addlinespace[2pt]
		Direct (Qwen) & Q & 47.5 & 20.0 & 17.5 & 47.5 & 27.5 & 57.5 & 25.0 & 12 & 34.64 \\
		Direct (Gemini) & G & \best{95.0} & 70.0 & 85.0 & 70.0 & 65.0 & 75.0 & \second{90.0} & 4 & 78.57 \\
		\addlinespace[5pt]
		\rowcolor{gray!12} \multicolumn{11}{l}{\textit{(b): T2I Agents}} \\
		\addlinespace[2pt]
		VisualPrompter & F & 42.5 & 65.0 & 30.0 & 40.0 & 30.0 & 57.5 & 35.0 & 11 & 42.86 \\
		T2I-Copilot & F & 70.0 & 65.0 & 57.5 & 77.5 & 55.0 & \third{85.0} & 47.5 & 9 & 65.36 \\
		Gen-Searcher & Q & \third{90.0} & 60.0 & 72.5 & 50.0 & 55.0 & 70.0 & 75.0 & 7 & 67.50 \\
		OctoT2I & S & 67.5 & 62.5 & 37.5 & 72.5 & 40.0 & 50.0 & 35.0 & 10 & 52.14 \\
		GEMS & Z & 89.0 & \third{92.0} & \second{91.5} & \third{87.0} & 74.5 & 84.5 & 87.0 & \third{3} & \third{86.50} \\
		Qwen-PE & Q & 85.0 & 62.5 & 67.5 & \best{92.5} & \second{77.5} & \third{85.0} & 37.5 & 6 & 72.50 \\
		GenClaw & G & \second{92.5} & \best{97.5} & \third{90.0} & \second{87.5} & \best{95.0} & \best{92.5} & \best{95.0} & \best{1} & \best{92.86} \\
		\addlinespace[5pt]
		\rowcolor{gray!12} \multicolumn{11}{l}{\textit{(c): Evolutionary Prompt Optimization}} \\
		\addlinespace[2pt]
		GEPA\textsuperscript{*} & Q & 77.5 & 42.5 & 62.5 & 82.5 & 62.5 & 62.5 & 75.0 & 8 & 66.43 \\
		\midrule
		\rowcolor{gray!12} \multicolumn{11}{l}{\textit{(d): Ours}} \\
		\addlinespace[2pt]
		Ours (Qwen) & Q & \third{90.0} & 75.0 & 50.0 & \second{87.5} & 67.5 & \second{90.0} & 70.0 & 5 & 75.71 \\
		Ours (Gemini) & G & \third{90.0} & \second{92.5} & \best{92.5} & \second{87.5} & \third{75.0} & \third{85.0} & \third{87.5} & \second{2} & \second{87.14} \\
		\bottomrule
	\end{tabular}
\end{table*}

\begin{table*}[t]
	\centering
	\caption{Sub-item results on Qwen-Image-Bench. The top three results are marked in
		\best{bold red}, \second{underlined blue}, and
		\third{italic green}, respectively.
		Lower ranks and higher scores are better.}
	\vspace{-2mm}
	\label{tab:sub_qib}
\small
\setlength{\tabcolsep}{2.5pt}
	\renewcommand{\arraystretch}{1.10}
	\begin{tabular}{@{}ll *{7}{r}@{}}
		\toprule
		Method & Gen.
		& Quality & Aesthetics & Alignment & \makecell{Real-world\\Fidelity} & \makecell{Creative\\Generation}
		& \makecell{Rank$\downarrow$} & \makecell{Overall$\uparrow$} \\
		\midrule
		\rowcolor{gray!12} \multicolumn{9}{@{}l}{\textit{(a) Direct Generation}} \\
		\addlinespace[2pt]
		Direct (Qwen) & Q
		& 53.40 & 54.54 & 52.62 & 50.90 & 53.52
		& 8 & 53.03 \\
		Direct (Gemini) & G
		& \third{54.48} & \second{61.95} & \best{62.17} & \second{55.01} & \second{65.65}
		& \second{2} & \second{59.91} \\
		\addlinespace[5pt]
		\rowcolor{gray!12} \multicolumn{9}{@{}l}{\textit{(b) T2I Agents}} \\
		\addlinespace[2pt]
		VisualPrompter & F
		& 42.67 & 34.54 & 19.27 & 35.81 & 15.90
		& 12 & 30.35 \\
		T2I-Copilot & F
		& 48.19 & 51.49 & 44.81 & 41.23 & 38.30
		& 9 & 45.19 \\
		Gen-Searcher & Q
		& \second{55.01} & 57.27 & 56.45 & 52.21 & 58.86
		& 5 & 56.09 \\
		OctoT2I & S
		& 47.29 & 43.84 & 42.60 & 42.46 & 32.75
		& 11 & 42.65 \\
		GEMS & Z
		& 51.49 & 55.24 & 54.14 & 48.00 & 54.59
		& 7 & 53.13 \\
		Qwen-PE & Q
		& \best{55.26} & \third{60.49} & 58.17 & 51.95 & 62.03
		& \third{3} & \third{57.84} \\
		GenClaw & G
		& 53.10 & 59.19 & \third{59.67} & \third{52.63} & \third{62.41}
		& 4 & 57.47 \\
		\addlinespace[5pt]
		\rowcolor{gray!12} \multicolumn{9}{@{}l}{\textit{(c) Evolutionary Prompt Optimization}} \\
		\addlinespace[2pt]
		GEPA\textsuperscript{*} & Q
		& 43.54 & 45.82 & 44.55 & 40.87 & 36.95
		& 10 & 43.14 \\
		\midrule
		\rowcolor{gray!12} \multicolumn{9}{@{}l}{\textit{(d) Ours}} \\
		\addlinespace[2pt]
		Ours (Qwen) & Q
		& 50.94 & 54.36 & 56.03 & 52.47 & 54.97
		& 6 & 54.81 \\
		Ours (Gemini) & G
		& 54.43 & \best{63.17} & \second{61.73} & \best{55.65} & \best{65.69}
		& \best{1} & \best{60.03} \\
		\bottomrule
	\end{tabular}
\end{table*}

%% file: appendix/figs.tex
\begin{figure*}[t]
	\centering
	\includegraphics[width=\linewidth]{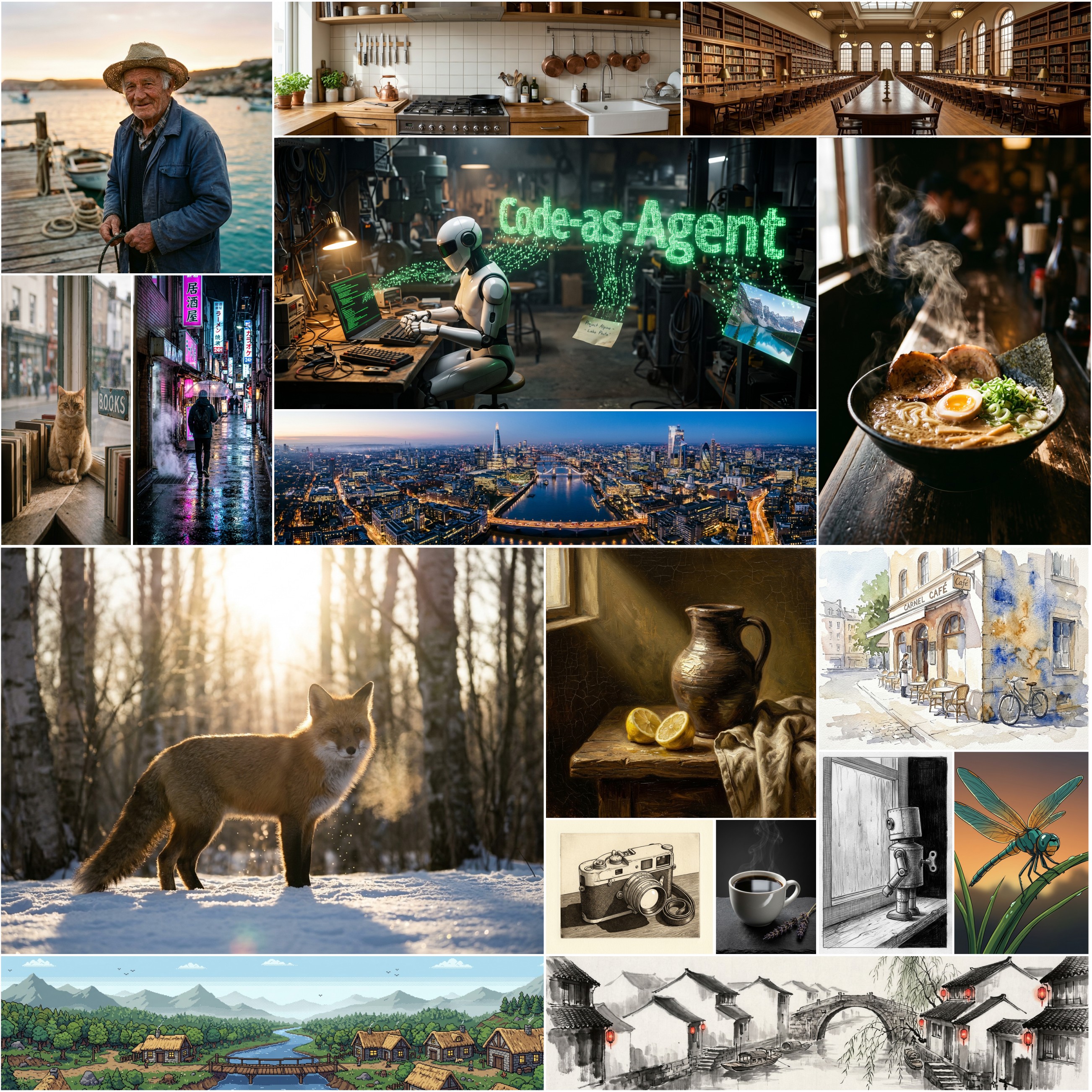}
    \vspace{-5mm}
	\caption{Visual examples of our Code-as-Agent (Gemini).}
	\label{fig:ourgemini}
\end{figure*}

\begin{figure*}[t]
	\centering
	\includegraphics[width=\linewidth]{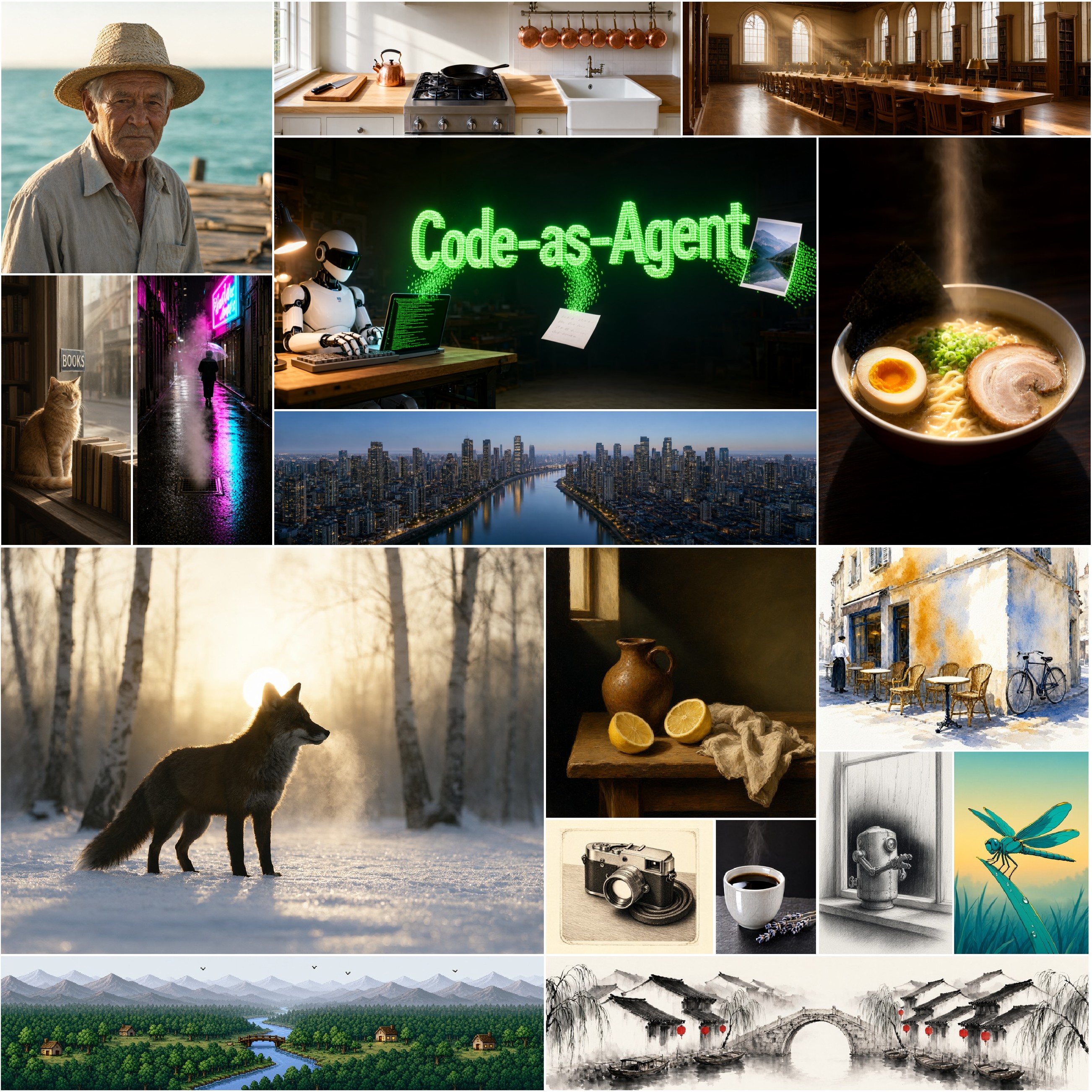}
    \vspace{-5mm}
	\caption{Visual examples of our Code-as-Agent (Qwen).}
	\label{fig:ourqwen}
\end{figure*}

\begin{figure*}[t]
	\centering
	\includegraphics[width=\linewidth]{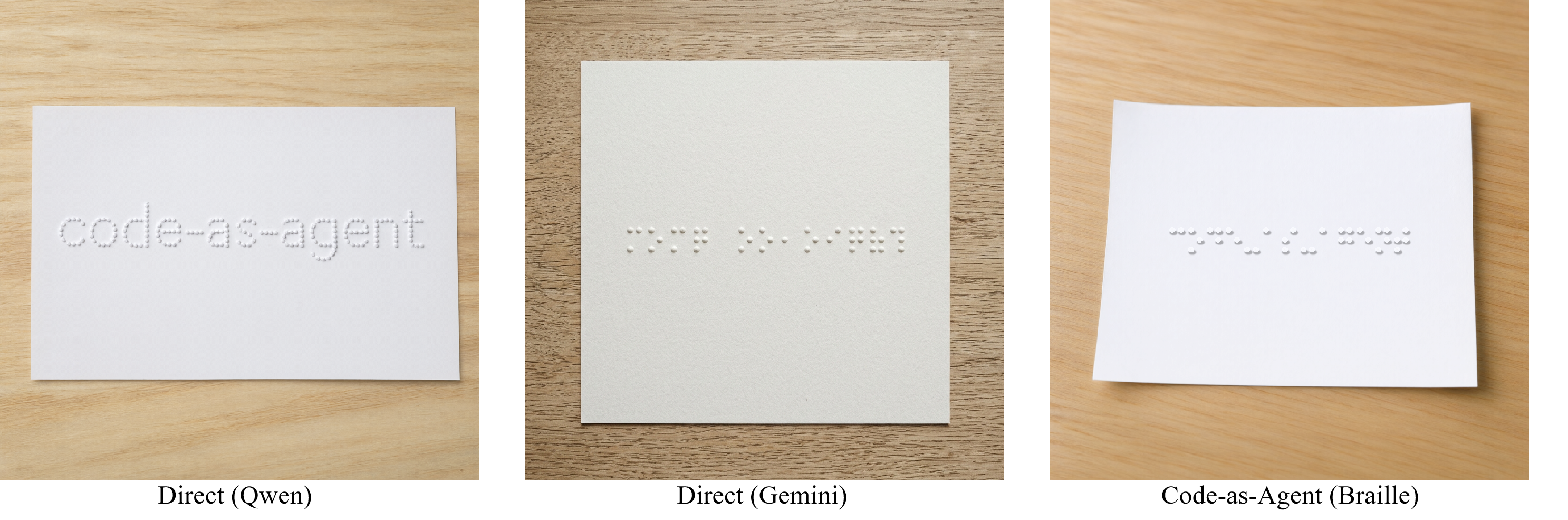}
    \vspace{-5mm}
	\caption{Visual comparison in braille generation. The prompt is ``A white paper slip lying flat on a light-colored wooden table, top-down view. In the center of the slip, the text 'code-as-agent' is written in raised Braille dots. Only the raised Braille dot pattern should be visible in the image; no readable ordinary text, letters, or digits may appear, and the Braille content must not be spelled out with ordinary letters.'' Only Code-as-Agent (Braille) generate the right braille characters: { \scriptsize\protect\braille{code-as-agent}}.}
	\label{fig:braille}
\end{figure*}